\documentclass[10pt,twocolumn,letterpaper]{article}
\usepackage{times,xspace}
\usepackage[dvipsnames]{xcolor}
\usepackage{graphicx,amsmath,amssymb,booktabs}
\usepackage[numbers,sort&compress]{natbib}
\usepackage[format=plain,labelformat=simple,labelsep=period,font=small,compatibility=false]{caption}
\usepackage[font=footnotesize,skip=3pt,subrefformat=parens]{subcaption}
\usepackage[shortlabels,inline]{enumitem}
\usepackage[hyphens]{url}
\definecolor{linkblue}{rgb}{0.21,0.49,0.74}
\usepackage[breaklinks,colorlinks,allcolors=linkblue]{hyperref}
\usepackage{placeins,float}
\usepackage[letterpaper,textwidth=6.875in,textheight=8.875in,top=1in,hmarginratio=1:1,headheight=0pt,headsep=0pt,footskip=25pt]{geometry}
\renewcommand{\textfraction}{0.01}

\renewcommand{\dblfloatpagefraction}{0.85}
\renewcommand{\dbltopfraction}{0.99}
\makeatletter
\newcommand{\preprinttitle}{%
  \begin{center}
  {\Large\bfseries\@title\par}
  \vspace{12pt}
  {\@author\par}
  \vspace{5pt}
  \end{center}%
  \begin{minipage}{\textwidth}
\centering
\includegraphics[width=0.84\linewidth]{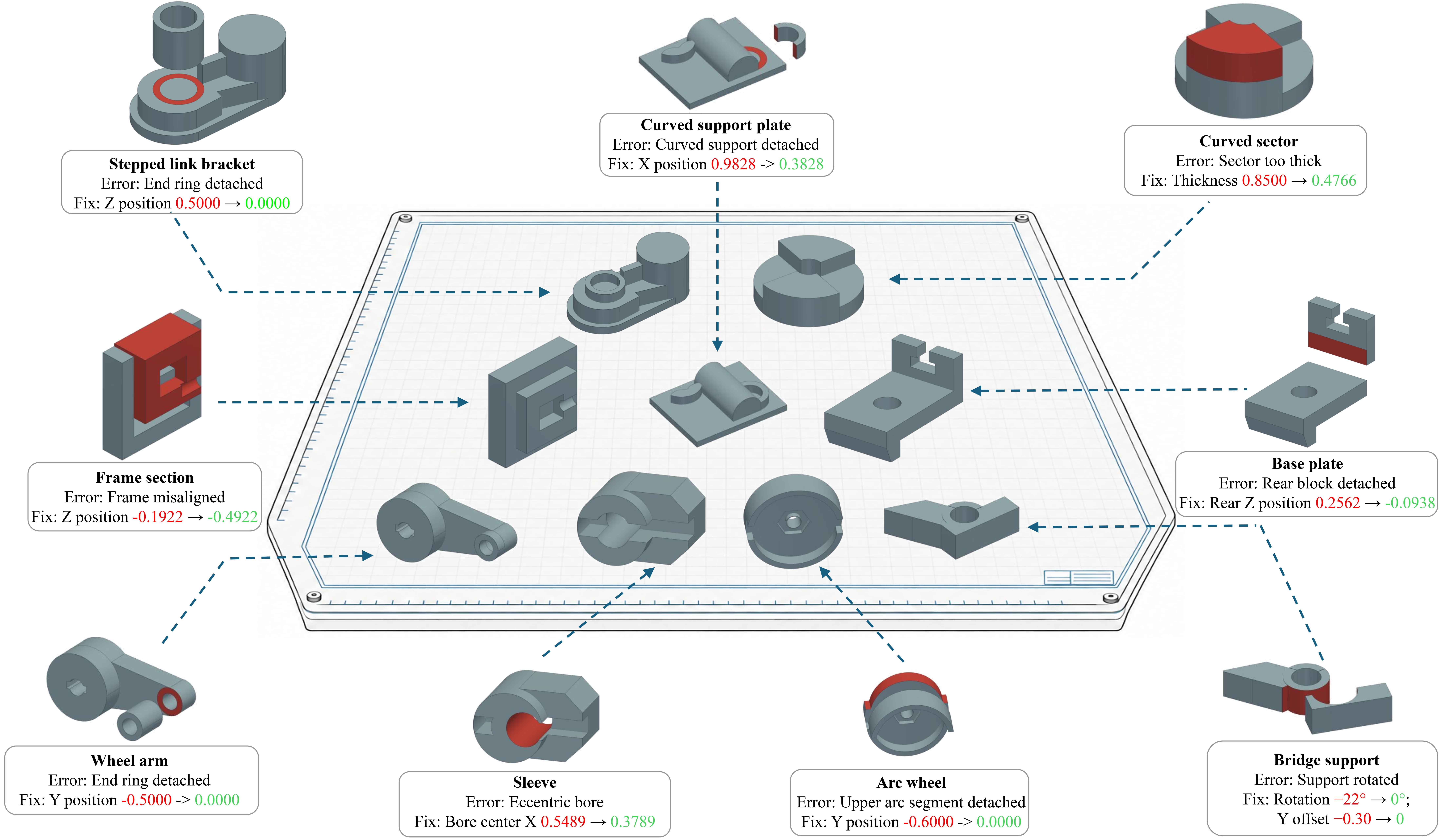}
\captionsetup{hypcap=false}
\captionof{figure}{
NumCAD improves numerical reasoning to correct geometric errors, including detached components, misaligned structures, and inaccurate dimensions, enabling more accurate parametric CAD reconstruction from a single image.
}
\label{fig:teaser}%
\end{minipage}

  \vspace{12pt}%
}
\renewenvironment{abstract}{\centerline{\large\bfseries Abstract}\vspace{12pt}\noindent\itshape\ignorespaces}{\par\vspace{12pt}}
\renewcommand{\section}{\@startsection{section}{1}{\z@}{-10pt plus -2pt minus -2pt}{7pt}{\large\bfseries}}
\renewcommand{\subsection}{\@startsection{subsection}{2}{\z@}{-8pt plus -2pt minus -2pt}{5pt}{\normalfont\fontsize{11}{13}\selectfont\bfseries}}
\renewcommand{\subsubsection}{\@startsection{subsubsection}{3}{\z@}{-6pt plus -2pt minus -2pt}{3pt}{\normalfont\normalsize\bfseries}}
\makeatother

\title{Numbers Matter: Rethinking Numerical Reasoning for CAD Generation}
\author{\begin{minipage}{\textwidth}\centering\normalsize
Zhenshan Tan\textsuperscript{1}, Kesen Zhao\textsuperscript{2}, Zhouli Yu\textsuperscript{1}, Xianyi Chen\textsuperscript{1}, Ran Chen\textsuperscript{3},\\[3pt]
Qi Cui\textsuperscript{1}, Qi Guo\textsuperscript{4}, Tianrun Chen\textsuperscript{5}, Deyi Ji\textsuperscript{5}, Qi Zhu\textsuperscript{5},\\[3pt]
Lanyun Zhu\textsuperscript{6}, Xingyu Zhu\textsuperscript{7}, Yi Tan\textsuperscript{2}, Cheng Chen\textsuperscript{2}\\[7pt]
\small
\textsuperscript{1}Nanjing University of Information Science and Technology\\
\textsuperscript{2}Nanyang Technological University\\
\textsuperscript{3}Shanghai Jiao Tong University\quad
\textsuperscript{4}Inner Mongolia University\\
\textsuperscript{5}Moxin Technology\quad
\textsuperscript{6}Tongji University\quad
\textsuperscript{7}National University of Singapore
\end{minipage}}
\date{}
\hypersetup{pdftitle={Numbers Matter: Rethinking Numerical Reasoning for CAD Generation},
 pdfauthor={Zhenshan Tan, Kesen Zhao, Zhouli Yu, Xianyi Chen, Ran Chen, Qi Cui, Qi Guo, Tianrun Chen, Deyi Ji, Qi Zhu, Lanyun Zhu, Xingyu Zhu, Yi Tan, Cheng Chen}}

\begin{document}
\twocolumn[\preprinttitle]
\begin{abstract}
	Recent advances in multimodal large language models have enabled the generation of executable parametric CAD programs from images, combining modeling operations with numerical parameters. Yet, knowing which operations to perform is not enough to reconstruct the correct geometry; the numerical parameters determine what these operations actually construct. Unlike ordinary text, CAD numbers are continuous and spatially interdependent, jointly defining the final 3D shape. While existing methods largely focus on planning modeling operations, numerical parameters are still commonly predicted as text tokens, without fully capturing their underlying structure. To address this, we propose NumCAD, which models numerical structure both across parameters and within individual values. First, we propose a Numeric Structure-Aware Loss that incorporates numerical proximity and place-value information into token-level supervision through digit-wise interval distances. Second, we introduce a Numeric Blueprint that establishes the coarse spatial layout of each construction step in a canonical coordinate system, guiding precise parameter generation.  Furthermore, we leverage the executability of CAD programs to develop geometry-feedback-guided self-distillation, which selects high-quality construction trajectories through geometric verification and distills them back into the model. Experimental results show that our method outperforms existing approaches conditioned on both multi-view images and point clouds, despite using only a single image as input.
\par\noindent Project page: {\urlstyle{same}\url{https://tanxserious.github.io/NumCAD/}}
\end{abstract}

\section{Introduction}
\label{sec:introduction}

Recent advances in multimodal large language models (MLLMs) have extended visual understanding from object recognition to more complex reasoning, including spatial interpretation, image analysis, and structured program generation \cite{bai2025qwen25vl,zhu2025internvl3,bai2025qwen3vl}. Yet understanding spatial relationships does not necessarily mean expressing them with accurate numbers. This gap is particularly evident in parametric computer-aided design (CAD) program generation. Recent work has used LLMs and MLLMs to translate text descriptions or single images into executable CAD programs \cite{doris2025cadcoder,li2026recad,niu2026cadrl}. Here, models must predict not just individual coordinates, but sets of numerical parameters that jointly define a 3D object. CAD programs depend on two equally important types of information: operations specify how to construct a model, while numerical parameters determine the geometry these operations actually produce. Sketches, extrusions, and Boolean operations define the construction process; workplane origins, profile coordinates, and extrusion depths instantiate it as concrete geometry. These values are coupled across successive construction steps. An error in a single parameter can change contacts, intersections, or even the outcome of Boolean operations. Numerical accuracy is therefore as essential to geometric correctness as the choice of modeling operations.

Nevertheless, much of the progress in LLM-based CAD generation has centered on planning or improving construction operations, for example by planning modeling steps before producing code \cite{guan2025cadcoder,xu2026hiercad}. Although recent studies have also introduced numerical supervision, parameter grounding, or visual feedback \cite{niu2026cadrl,xu2026hiercad,wang2025cadfusion}, numerical parameters are still commonly generated as text tokens alongside operations, and their structure warrants closer study.
At first glance, the emphasis on structure seems justified:
previous studies have shown that incorrect structures
are a major source of geometric reconstruction errors
\cite{guan2025cadcoder,xu2026hiercad}.
\textbf{But does correcting the structure necessarily correct the geometry?} We conduct a controlled replacement study of model outputs. When the model is given the ground-truth operation sequence but must still predict numerical parameters, its Chamfer Distance (CD) changes little compared with unconstrained generation. In contrast, additionally providing the ground-truth coarse position and spatial extent of each construction step, while leaving precise parameter prediction to the model, reduces mean CD by approximately 60\%. These results suggest that correcting operations alone is insufficient; coarse spatial information plays a decisive role in accurate geometric reconstruction.

We argue that the central difficulty is not merely the accuracy of individual predictions, but the lack of explicit modeling of numerical structure at two levels. \textbf{Within a parameter, digits have numerical structure.} Unlike ordinary text categories, decimal digits form ordered numerical values with place-dependent significance. Nearby numerical values should incur similar error costs, while errors at different decimal places correspond to different magnitudes. Standard token-level cross-entropy does not explicitly encode these relationships, even when generating executable CAD code \cite{doris2025cadcoder,kolodiazhnyi2025cadrille,rukhovich2025cadrecode}. \textbf{Across parameters, numbers also have spatial dependencies.} Workplane positions, profile coordinates, and extrusion depths jointly determine the 3D extent of a construction step. For example, a workplane at $z=-0.30$ extruded by $0.60$ along $+Z$ produces a top face at $z=0.30$. Such values must agree with an overall spatial layout rather than be decided in isolation. Yet autoregressive code generation typically determines these relationships implicitly, one parameter at a time, without first establishing a shared spatial reference across construction steps.  Therefore, effective CAD numerical modeling should capture both spatial dependencies across parameters and numerical structure within each parameter.

Motivated by these observations, we propose NumCAD, which improves numerical modeling at both levels. For numerical structure within individual values, we propose a Numeric Structure-Aware Loss. Conventional cross-entropy supervises digits as discrete classes without explicitly representing numerical distance or decimal place value \cite{zausinger2025regress}. Our loss instead uses the distance between the target value and the interval of values that can still be completed after choosing a candidate digit. This provides a numerical-distance-aware training signal at each digit position, without adding a separate regression head or changing text decoding. To address the lack of explicit spatial relationships across parameters, we introduce a Numeric Blueprint based on the chain-of-thought (CoT). Rather than specifying modeling operations alone, the blueprint first summarizes the operation and sketch structure of each construction step, and then augments it with a coarse spatial extent in a shared world coordinate system. These step-wise spatial extents provide explicit geometric references for workplane positions, profile coordinates, and extrusion depths that are otherwise distributed across the program. The model then generates precise CAD parameters conditioned on this blueprint, allowing them to be coordinated with the overall spatial layout rather than predicted independently.

While these designs use geometric information to guide numerical prediction, the executability of CAD programs also makes it possible to feed the resulting geometry back into learning. We find that executing and rendering programs generated from candidate blueprints allows us to identify better plans using their agreement with the input image, without ground-truth CAD at inference time (see \ref{sec:exp_sd}). Building on this observation, we introduce geometry-feedback-guided self-distillation. We sample multiple numerical blueprints from the current model, execute the corresponding programs, and use geometric verification together with available training supervision to select high-quality on-policy construction trajectories. We then distill these trajectories back into the model. In this way, improvements obtained through sampling and geometric verification can be transferred to single-pass generation, reducing geometric errors on challenging examples without additional test-time search.

Extensive experiments demonstrate the effectiveness of NumCAD.
Notably, despite using only a single input image, our method
outperforms existing state-of-the-art approaches that leverage
multiple images and point clouds as input. Our main contributions are summarized as follows:
\begin{itemize}
	\item \textbf{Numeric Structure-Aware Loss.} We introduce digit-wise interval distances into token-level supervision to reflect numerical proximity and decimal place value, without adding a regression head or changing the decoding procedure.
	\item \textbf{Numeric Blueprint.} We extend structural CoT planning with a numerical blueprint in a canonical coordinate system, defining the coarse spatial layout of each construction step before predicting precise parameters.
	\item \textbf{Geometry-feedback-guided self-distillation.} We use executable geometric verification to select high-quality trajectories sampled from the model and distill them back into the model, improving geometric reconstruction in single-pass inference.
\end{itemize}

\section{Related Work}
\label{sec:related_work}

\subsection{CAD Generation}
\label{sec:cad_generation}

Early CAD generation methods focus on modeling construction histories~\citep{seff2022vitruvion,zhou2023cadparser,sun2025sketch2seq}. DeepCAD~\citep{wu2021deepcad} represents CAD operations and parameters as sequences, while SkexGen~\citep{xu2022skexgen} learns disentangled representations of CAD topology and geometry. Recent LLM- and MLLM-based methods~\citep{yuan2024opencad,pyatov2026cadfs,chen2026unicad} can be broadly categorized into three directions.

Language-driven methods translate design descriptions into CAD sequences or executable programs~\citep{zhang2025flexcad,li2026seekcad}, including Text2CAD~\citep{khan2024text2cad}, CAD-Llama~\citep{li2025cadllama}, and CAD-Coder~\citep{guan2025cadcoder}, which leverage language modeling and structured reasoning for CAD generation. {Multimodal methods}~\citep{li2025llm4cad,alam2025gencad,li2025caddreamer} incorporate sketch images~\citep{wu2024cadvlm}, single images~\citep{chen2025cadcrafter,doris2025cadcoder}, and 3D geometric or multi-view inputs~\citep{rukhovich2025cadrecode,xu2024cadmllm,kolodiazhnyi2025cadrille}. CAD-GPT~\citep{wang2025cadgpt} additionally introduces spatial reasoning for 3D positions and sketch-plane orientations. {Feedback-driven methods}~\citep{yuan2026cadrefiner,kabisov2026cadreasoner,zhai2026concad}, such as CADFusion~\citep{wang2025cadfusion} and CAD-Assistant~\citep{mallis2025cadassistant}, employ visual feedback and tool execution to refine CAD models~\citep{elistratov2026cadevolve}. Despite these advances, accurately modeling the numerical relationships underlying CAD geometry remains challenging.

\begin{figure*}[t]
	\centering
	\includegraphics[width=\textwidth]{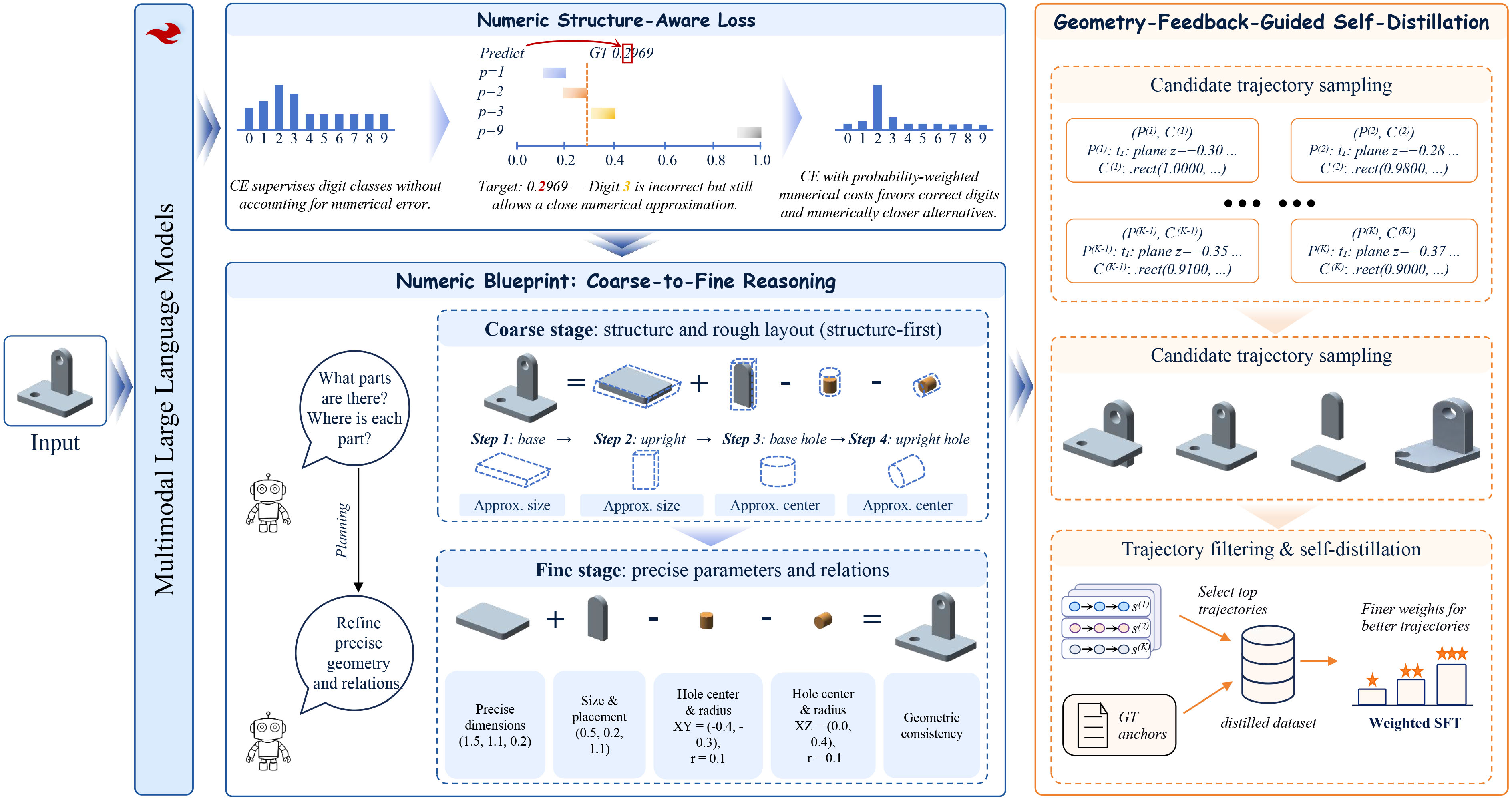}
	\caption{
		\textbf{Overview of NumCAD.}
		NumCAD consists of three components.
		First, a \textbf{Numerical Structure-Aware Loss}
		introduces distance-aware supervision for digit predictions.
		Second, a \textbf{Numeric Blueprint} establishes the
		coarse spatial layout of individual CAD construction steps,
		conditioning subsequent precise numerical parameter
		generation.
		Finally, \textbf{Geometry-Feedback-Guided Self-Distillation}
		selects high-quality blueprint--code trajectories through
		geometric verification and transfers them into the model
		through supervised learning.
	}
	\label{fig:framework}
\end{figure*}

\subsection{Numerical Handling in CAD Generation}
\label{sec:cad_numerical_handling}

Recent studies have explored different ways to improve numerical prediction~\citep{qin2025drawing2cad,dupont2024transcad}. CAD-RL~\citep{niu2026cadrl} assigns higher loss weights to numerical parameters to emphasize their importance during training. Number Token Loss (NTL)~\citep{zausinger2025regress} further considers the numerical difference between predicted and target number tokens when computing the training loss. Img2CAD~\citep{you2025img2cad} uses a separate module to directly regress continuous geometric parameters, rather than generating numerical tokens autoregressively. Pointer-CAD~\citep{qi2026pointer} introduces pointers to select existing B-rep faces and edges for modeling operations, reducing geometric entity selection errors and quantization-induced topological inaccuracies. Pointer-CAD v2~\citep{qi2026pointercadv2} further predicts precise dimensional values in advance and stores them for direct reuse in subsequent modeling commands. While these methods address numerical prediction through loss weighting, token-level supervision, separate regression, geometric entity selection, or explicit parameter reuse, they do not employ the same combination of step-wise coarse spatial modeling and digit-wise numerical supervision as NumCAD.

In contrast, NumCAD introduces two complementary mechanisms. Numeric Blueprint represents the coarse spatial extent of each construction step in a shared coordinate system, together with its construction information, providing geometric references for subsequent precise parameter generation. Unlike storing complete dimensional values for later reuse, it establishes spatial relationships across modeling steps. Numeric Structure-Aware Loss further measures the distance between the target value and the interval of possible numerical completions after each digit prediction, providing more informative supervision for fixed-precision CAD parameters. Together, these mechanisms address both spatial dependencies across parameters and numerical structure within individual values.

\section{Method}
\label{sec:method}

\subsection{Numerical Structure-Aware Loss}
\label{sec:method_structure_aware}

Standard cross-entropy treats incorrect digits as categorical
errors, without considering how each digit choice affects the
possible numerical values completed by subsequent digits.
We introduce Numerical Structure-Aware Loss, which evaluates
each candidate digit according to the minimum numerical error
that remains unavoidable after completing the remaining digits.
This provides distance-aware supervision while preserving the
original autoregressive output space.

We apply the loss to numerical parameters represented with
one integer digit and four decimal places, with the sign and
decimal point excluded from digit supervision. For a target
value $v^*$, let $V=10^4|v^*|$. We consider five digit
positions, from the integer place to the fourth decimal
place, with corresponding place values
$u_k\in\{10^4,10^3,10^2,10,1\}$.
Let $A_k$ denote the integer contribution of the
ground-truth prefix. If the current digit is set to
$d\in\{0,\ldots,9\}$, the remaining digits can complete
a value within
\begin{equation}
	\mathcal I_k(d)=
	[A_k+du_k,\ A_k+(d+1)u_k-1].
	\label{eq:nsa_interval}
\end{equation}
The corresponding normalized interval distance is

\begin{equation}
\begin{aligned}
D_k(d) &= \min\left\{
1,\ 10^{-4}\operatorname{dist}(V,\mathcal I_k(d))
\right\},\\
\operatorname{dist}(V,[a,b]) &= \max(a-V,V-b,0).
\end{aligned}
\label{eq:nsa_distance}
\end{equation}

Thus, the loss reflects the numerical error that cannot be
corrected by any subsequent digit completion, rather than
simply measuring the difference between digit labels.

Let $\mathcal D$ denote eligible digit positions in the supervised
code, and let $\pi_{\theta,j}(d)$ be the model probability of digit
$d$ at position $j$, normalized over the ten digit tokens.
The proposed loss is
\begin{equation}
	\begin{aligned}
		\mathcal L_{\mathrm{NSA}}
		&=\frac{1}{Ns_{\mathrm{loss}}}
		\sum_{j\in\mathcal D}\sum_{d=0}^{9}
		\pi_{\theta,j}(d)D_j(d),\\
		\mathcal L_{\mathrm{num}}
		&=\mathcal L_{\mathrm{CE}}
		+\lambda\mathcal L_{\mathrm{NSA}},
	\end{aligned}
	\label{eq:nsa_loss}
\end{equation}
where $N$ is the number of supervised target tokens,
$s_{\mathrm{loss}}=0.2$, and $\lambda=1$.
The loss is computed under teacher forcing using the
ground-truth digit prefix. Signs, decimal points, other
program tokens, and one-decimal blueprint values are excluded.
Both training and inference retain the original language
model's token head and decoding procedure.

\subsection{Numeric Blueprint}
\label{sec:method_blueprint}

Parameters such as workplane positions, profile coordinates, and
extrusion depths may be distributed across different parts of a CAD
program, although they jointly determine the geometry of a feature.
The Numeric Blueprint establishes a coarse spatial reference for
each construction step, conditioning subsequent precise parameter
generation on a shared geometric layout.

\paragraph{Canonicalization.}
A single image does not uniquely determine the absolute position
and scale of a CAD model. Given a ground-truth program $C^*$,
we execute it to obtain $G^*=\mathcal{E}(C^*)$. Let $\mathbf c$
be the center of its axis-aligned bounding box (AABB), and $e$
its longest side. We set $s=1.5/e$ and transform positions
$\mathbf p$ and lengths $\ell$ as
\begin{equation}
	\widetilde{\mathbf p}=s(\mathbf p-\mathbf c),
	\qquad
	\widetilde{\ell}=s\ell.
	\label{eq:cad_canonicalization}
\end{equation}
Workplane directions remain unchanged. We rewrite the corresponding
parameters according to their operation semantics and retain four
decimal places, obtaining the canonicalized program $\widetilde C^*$.

\paragraph{Blueprint representation.}
For a canonicalized program containing $T$ sketch-based construction
steps, we extract a blueprint $P^*=(p_1^*,\ldots,p_T^*)$ through
program tracing. Each step is represented as
\begin{equation}
	\begin{aligned}
		p_t&=(o_t,\mathbf u_t,\mathbf n_t,q_t,\mathbf b_t),\\
		\mathbf b_t&=(x_t^-,x_t^+,y_t^-,y_t^+,
		z_t^-,z_t^+),
	\end{aligned}
	\label{eq:numeric_blueprint}
\end{equation}
where $o_t$ denotes the composition operation (e.g., new,
union, or cut), $\mathbf u_t$ and $\mathbf n_t$
represent the workplane axes, $q_t$ summarizes the sketch operations,
and $\mathbf b_t$ encodes the coarse spatial extent of the geometry
constructed at step $t$, represented by the minimum and maximum
coordinates along the three world axes. These coordinates are
obtained by tracing workplanes, profiles, and extrusions, and are
rounded to one decimal place. Using a shared world coordinate
system allows different construction steps to be spatially
coordinated despite their potentially different local workplanes.

\paragraph{Blueprint-conditioned generation.}
We serialize the blueprint as a readable prefix and concatenate it
with the canonicalized CAD program to form
$Y^*=[P^*;\widetilde C^*]$. A single autoregressive model predicts
the blueprint and then generates the CAD program:
\begin{equation}
	p_\theta(P,C\mid I)
	=p_\theta(P\mid I)\,p_\theta(C\mid I,P).
	\label{eq:blueprint_factorization}
\end{equation}
Training uses standard token-level cross-entropy. At inference,
the blueprint is generated by the model itself rather than supplied
as ground truth. It serves as conditioning context instead of a
hard geometric constraint, providing explicit spatial references
for subsequent precise parameter prediction without introducing
a separate planner or numerical prediction head.

\subsection{Geometry-Feedback-Guided Self-Distillation}
\label{sec:method_selfdistill}

Although the Numeric Blueprint provides spatial guidance,
an incorrectly predicted blueprint may still produce geometry
inconsistent with the input image. We therefore use executable
geometric feedback to identify better blueprint--code trajectories
and transfer them into the model through self-distillation.

\paragraph{Executable verification and candidate exploration.}
We execute and render candidate programs from a fixed viewpoint
and measure their silhouette agreement with the input image.
Let $\mathcal R$ denote the renderer and $\mathcal M$ denote
foreground extraction, cropping, resizing, and centering.
The verification score is
\begin{equation}
	S(I,C)=
	\operatorname{IoU}\left(
	\mathcal M(I),
	\mathcal M(\mathcal R(\mathcal E(C)))
	\right).
	\label{eq:cad_verification}
\end{equation}
Programs that fail to execute or render receive a score of zero.
This 2D verification score requires no ground-truth CAD at
inference time and is distinct from the 3D metrics used for
evaluation.
Starting from a greedy baseline $(P^{(0)},C^{(0)})$, we sample
$K=8$ blueprints $P^{(k)}\sim p_\theta(P\mid I)$ and greedily
decode their corresponding programs
$C^{(k)}=\operatorname{Greedy}_\theta(C\mid I,P^{(k)})$.
The candidate with the highest verification score replaces
the baseline only when the improvement exceeds $\delta=0.02$:
\begin{equation}
	\widehat C=
	\begin{cases}
		C^{(k^*)}, & S_{k^*}>S_0+\delta,\\
		C^{(0)}, & \text{otherwise},
	\end{cases}
	\qquad
	k^*=\arg\max_{1\leq k\leq K}S_k,
	\label{eq:cad_selection}
\end{equation}
where $S_k=S(I,C^{(k)})$ and $S_0=S(I,C^{(0)})$.

\begin{table*}[t]
	\centering
	\caption{\textbf{Comparison with existing methods on
			DeepCAD and Fusion360.}
		We report mean/median CD ($\times10^3$), IoU (\%),
		and IR (\%). Training datasets and test-time inputs
		are specified for each method.
		NumCAD uses only one RGB image.
		D/N: estimated depth and normals;
		F360: Fusion360;
		Published baseline values follow their original
		evaluation protocols.}
	\label{tab:main_comparison}
	\setlength{\tabcolsep}{4.5pt}
	\resizebox{\textwidth}{!}{%
		\begin{tabular}{lllrrrr}
			\toprule
			Method & Training data & Input
			& CD Mean$\downarrow$ & CD Median$\downarrow$
			& IoU(\%)$\uparrow$ & IR(\%)$\downarrow$ \\
			\midrule
			
			\multicolumn{7}{l}{\textbf{DeepCAD Test Dataset}} \\
			\midrule
			
			AutoReverse~\citep{jobczyk2023autoreverse}
			& DeepCAD & 10 Gray
			& -- & 1.75 & -- & 18.40 \\
			
			DINOv2$\to$DeepCAD~\citep{wu2021deepcad}
			& DeepCAD & 1 RGB
			& -- & 1.26 & -- & 12.30 \\
			
			DINOv2$\to$HNC-CAD~\citep{xu2023hnccad}
			& DeepCAD & 1 RGB
			& -- & 2.14 & -- & 11.40 \\
			
			CADCrafter~\citep{chen2025cadcrafter}
			& DeepCAD & 1 RGB + estimated D/N
			& -- & 0.49 & -- & 4.20 \\
			
			LRM$\to$CAD-Recode~\citep{hong2024lrm,rukhovich2025cadrecode}
			& LRM pretrain + CAD-Recode & Multi-view $\to$ point cloud
			& 3.36 & 0.53 & 69.80 & 14.3 \\
			
			CAD-SIGNet~\citep{khan2024cadsignet}
			& DeepCAD & Point Cloud
			& 6.81 & 0.29 & 77.30 & 5.0 \\
			
			GACO-CAD~\citep{wang2025gaco}
			& CAD-Recode & 1 RGB + estimated D/N
			& -- & 0.33 & 75.44 & 1.57 \\
			
			Cadrille~\citep{kolodiazhnyi2025cadrille}
			& DeepCAD & 4 RGB + Point Cloud
			& 3.57 & 0.25 & 78.20 & 0.50 \\
			
			\midrule
			
			\textbf{NumCAD}
			& DeepCAD & 1 RGB
			& \textbf{1.77} & \textbf{0.22}
			& \textbf{82.54} & \textbf{0.78} \\
			
			\textbf{NumCAD}
			& DeepCAD + CAD-Recode + F360 & 1 RGB
			& \textbf{1.16} & \textbf{0.18}
			& \textbf{87.94} & \textbf{0.5} \\
			
			\midrule
			\multicolumn{7}{l}{\textbf{Fusion360 Test Dataset}} \\
			\midrule
			
			LRM$\to$CAD-Recode~\citep{hong2024lrm,rukhovich2025cadrecode}
			& LRM pretrain + CAD-Recode & Multi-view $\to$ point cloud
			& 4.33 & 0.62 & 62.50 & 18.70 \\
			
			CAD-SIGNet~\citep{khan2024cadsignet}
			& DeepCAD & Point Cloud
			& -- & 0.70 & 58.40 & 9.30 \\
			
			Cadrille~\citep{kolodiazhnyi2025cadrille}
			& DeepCAD & Point Cloud
			& -- & 0.66 & 63.70 & \textbf{0.60} \\
			
			GACO-CAD~\citep{wang2025gaco}
			& CAD-Recode & 1 RGB + estimated D/N
			& -- & 0.51 & 65.87 & 3.30 \\
			
			\midrule
			
			\textbf{NumCAD}
			& DeepCAD + CAD-Recode + F360 & 1 RGB
			& \textbf{4.24} & \textbf{0.30}
			& \textbf{70.33} & {9.9} \\
			
			\bottomrule
	\end{tabular}}
\end{table*}

\paragraph{Verified trajectory selection and self-distillation.}
To improve future predictions rather than only rerank current
candidates, we further distill high-quality trajectories on
the training set. We identify challenging examples whose greedy
predictions fail to execute, have approximate CD above $0.5$,
or have silhouette IoU below $0.95$. For these examples, we
sample and verify candidate blueprints. Offline filtering uses
both silhouette agreement and ground-truth geometric CD,
which is available only for training data. We retain executable
candidates and require at
least one candidate to improve over its greedy baseline by
more than $0.02$. Candidate scores combine silhouette agreement,
an auxiliary ground-truth CD reward, and a blueprint--code
inconsistency penalty of $0.05$.

For the retained candidate set $\mathcal A(I)$, we compute
temperature-normalized weights:
\begin{equation}
	w_k=
	\frac{\exp(s_k/\tau)}
	{\sum_{j\in\mathcal A(I)}\exp(s_j/\tau)},
	\qquad \tau=0.03,
	\label{eq:cad_distillation_weight}
\end{equation}
where $s_k$ is the combined candidate score. Each candidate
is repeated $\operatorname{round}(3w_k)$ times, and one
ground-truth blueprint--program pair is added as a supervision
anchor for each selected example. The resulting dataset
$\mathcal D_{\mathrm{SD}}$ is used for further supervised training:
\begin{equation}
	\begin{aligned}
		\mathcal L_{\mathrm{SD}}(\theta)
		&= -\mathbb E_{(I,Y)\sim\mathcal D_{\mathrm{SD}}}
		\left[
		\sum_{j=1}^{|Y|}
		\log p_\theta(Y_j\mid I,Y_{<j})
		\right],\\
		Y &= [P;C].
	\end{aligned}
	\label{eq:cad_selfdistillation}
\end{equation}
The CAD executor and renderer are used only for candidate
verification, with no gradients propagated through them.
Consequently, the model learns both the selected numerical
values and the blueprints leading to them, while final inference
requires only a single blueprint--code decoding pass.
Ground-truth geometry is used only for offline training-set
filtering, not for test-time verification.

\providecommand{\numdash}{--}

\section{Experiments}
\label{sec:experiments}

\subsection{Experimental Setup}
\label{sec:exp_setup}
\begin{figure*}[t]
	\centering
	\includegraphics[width=0.95\textwidth]{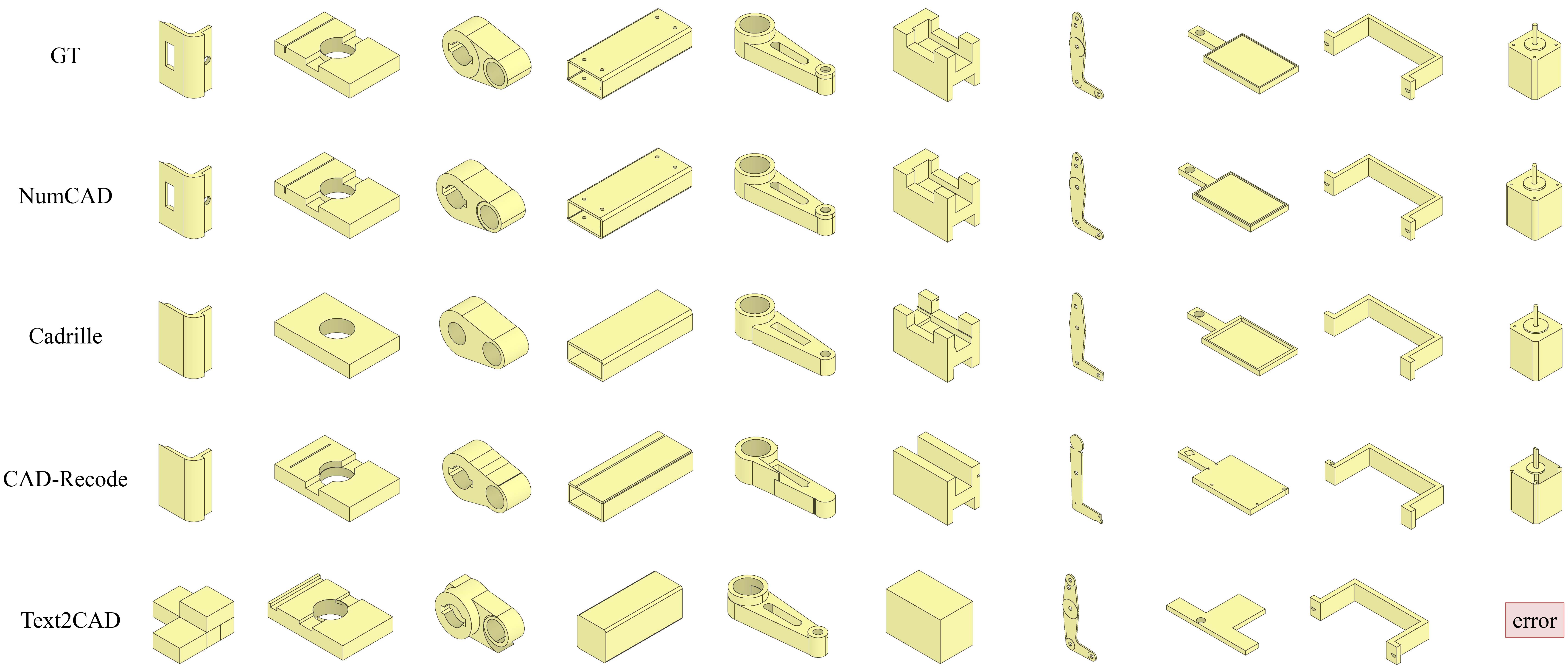}
	\caption{\textbf{Qualitative comparison of image-to-CAD
			reconstruction.}
		NumCAD preserves spatial connections and fine geometric
		dimensions while reducing missing features and distorted
		profiles in previous methods.}
	\label{fig:qual_main}
\end{figure*}

\begin{table}[t]
	\centering
	\caption{\textbf{Component ablation on DeepCAD.}
		Main components are added sequentially.}
	\label{tab:component_ablation}
	\setlength{\tabcolsep}{3.6pt}
	\resizebox{\columnwidth}{!}{%
		\begin{tabular}{lrrr}
			\toprule
			Method & CD Mean$\downarrow$
			& IoU(\%)$\uparrow$ & IR(\%)$\downarrow$ \\
			\midrule	
			Plain SFT
			& 3.1363 & 79.55 & 1.72 \\
			
			+ NSA Loss
			& 2.6264 & 81.03 & 1.20 \\
			
			+ Numeric Blueprint
			& 1.9729 & 82.53 & \textbf{0.71} \\
			
			+ Self-Distillation
			& \textbf{1.7741} & \textbf{82.54} & 0.78 \\
			
			\midrule
			\multicolumn{4}{l}{\emph{Alternative baselines (independent)}}\\
			
			SFT + Value-level MSE
			& 3.2744 & 77.46 & 3.14 \\
			
			NSA + Blueprint + Hard-Example SFT
			& 1.9829 & 81.92 & 0.83 \\
			
			\bottomrule
	\end{tabular}}
\end{table}

\textbf{Datasets.}
Following prior work, we use the standard training, validation,
and test splits of DeepCAD~\citep{wu2021deepcad} for image-to-CAD
generation. We additionally incorporate CAD-Recode~\citep{rukhovich2025cadrecode}
(approximately 1M samples) and Fusion360~\citep{willis2021fusion360} into the training data.
We evaluate NumCAD on the DeepCAD and Fusion360 test sets.

\textbf{Evaluation metrics.}
Following established CAD reconstruction protocols, we report
mean and median Chamfer Distance (CD), volumetric
Intersection-over-Union (IoU), and Invalidity Ratio (IR).
CD is measured from sampled points on reconstructed and
ground-truth surfaces and reported after multiplication by
$10^3$ (lower is better). IoU measures volumetric shape overlap
(higher is better), while IR represents the percentage of
generated programs that fail to produce a valid CAD solid
(lower is better).
Invalid outputs are assigned IoU $=0$.
Our evaluation follows the bounding-box-normalized CD protocol
with 8,192 sampled points.

\textbf{Implementation details.}
We build NumCAD on Qwen3-VL-8B-Instruct with a frozen
visual encoder and train on 8 NVIDIA A800 GPUs (80 GB each).
For DeepCAD evaluation, we train on either DeepCAD alone
or the combined DeepCAD, CAD-Recode, and Fusion360 datasets
for three epochs. For Fusion360 evaluation, we train on
the combined datasets for two epochs.
For numerical loss ablation, we compare CE alone,
CE with value-level MSE, and CE with Numerical
Structure-Aware (NSA) Loss, without Blueprint or
self-distillation. We further compare self-distillation
with hard-example SFT under matched additional training budgets.

\subsection{Comparison with Existing Methods}
\label{sec:exp_comparison}

\textbf{Quantitative comparison.}
Table~\ref{tab:main_comparison} compares NumCAD with existing
methods on DeepCAD and Fusion360. We report both DeepCAD-only
and combined-data training results. Unlike methods requiring
multiple views or additional geometric inputs, NumCAD uses
only a single RGB image.
On DeepCAD, NumCAD achieves competitive performance against
multi-view and point-cloud-based methods. Combined training
further improves reconstruction accuracy, demonstrating
the benefits of scaling numerical modeling to larger datasets.
On Fusion360, NumCAD achieves the lowest reported median CD
and highest IoU, demonstrating superior geometric reconstruction
accuracy.
Notably, although our IR is higher, we observe that some failed programs still preserve the
correct modeling steps and intended geometric structures,
despite failing to produce valid CAD solids.

\textbf{Qualitative comparison.}
Figure~\ref{fig:qual_main} shows that higher reconstruction
quality comes from more consistent numerical geometry,
rather than simply recognizing the required CAD operations.
In the second example (the slotted plate), Cadrille
reconstructs a simplified circular opening but misses
the surrounding cut and edge features, whereas NumCAD
retains their relative placement and extent.
This is the type of structural discrepancy that arises
when the dimensions and positions controlling successive
cuts do not agree.

\subsection{Effectiveness of Numerical Structure-Aware Loss}
\label{sec:exp_structure_loss}

\begin{figure}[!htbp]
	\centering
	\includegraphics[width=\columnwidth]{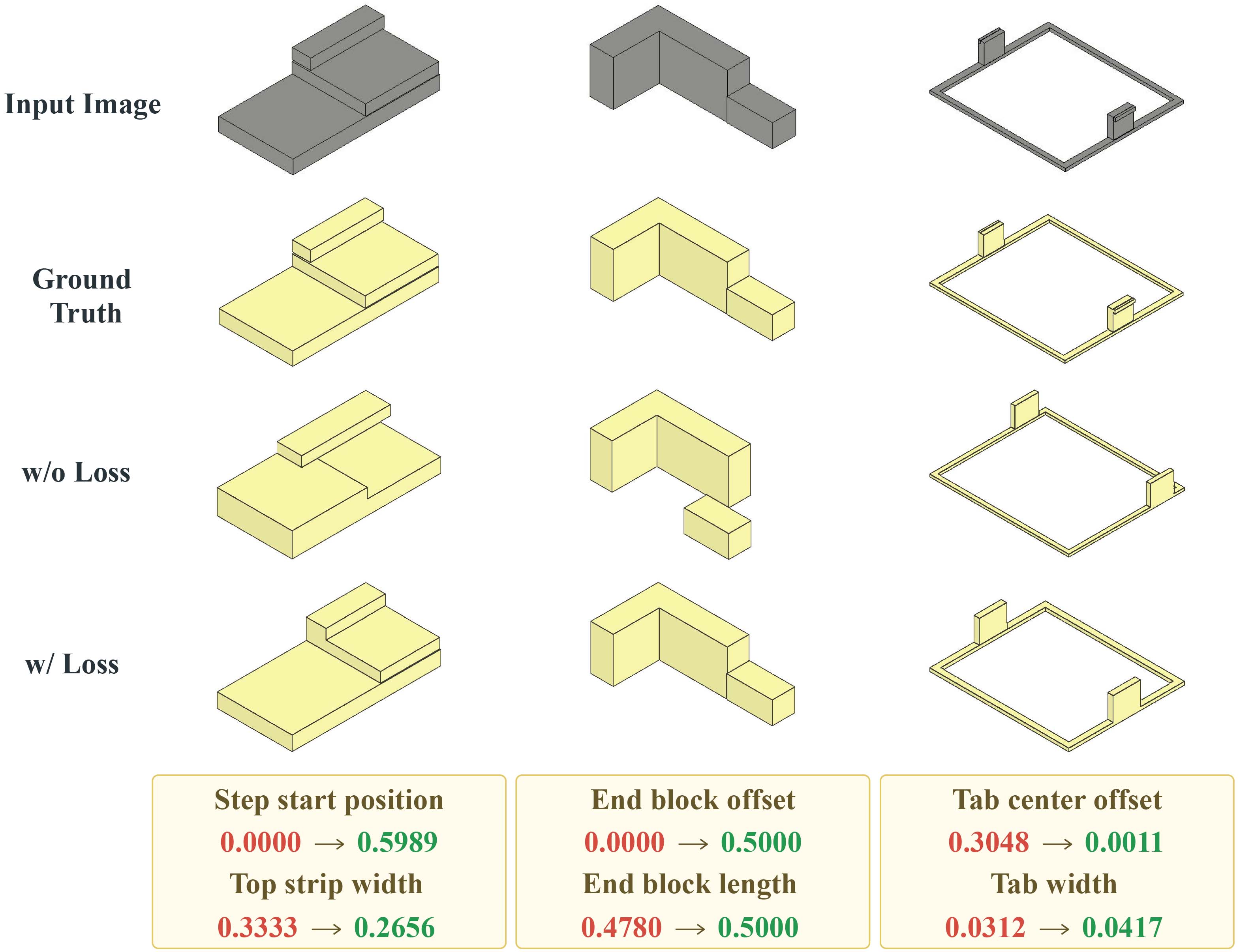}
	\caption{\textbf{Effect of Numerical Structure-Aware Loss.}
		By improving numerical predictions of positions,
		offsets, and dimensions, the loss reduces geometric
		distortions, disconnected components, and misplaced features.}
	\label{fig:structure_loss_qual}
\end{figure}

As shown in Table~\ref{tab:component_ablation},
direct value-level MSE supervision degrades reconstruction
performance compared with Plain SFT, whereas NSA Loss
improves all metrics. Unlike MSE on complete values,
NSA Loss considers decimal place value and possible
numerical completions at each digit, better aligning
supervision with autoregressive generation.
Figure~\ref{fig:structure_loss_qual} further shows that
NSA Loss corrects inaccurate step positioning and strip
width (first example), disconnected components caused
by incorrect offsets (second), and misplaced tabs (third).


\subsection{Effectiveness of Numeric Blueprint}
\label{sec:exp_blueprint}

\textbf{Quantitative evidence.}
In Table~\ref{tab:component_ablation},
incorporating Numeric Blueprint further improves
geometric reconstruction. This demonstrates the
importance of explicitly establishing spatial
relationships among numerical parameters before
generating precise CAD code.

\begin{figure}[!htbp]
	\centering
	\includegraphics[width=\columnwidth]{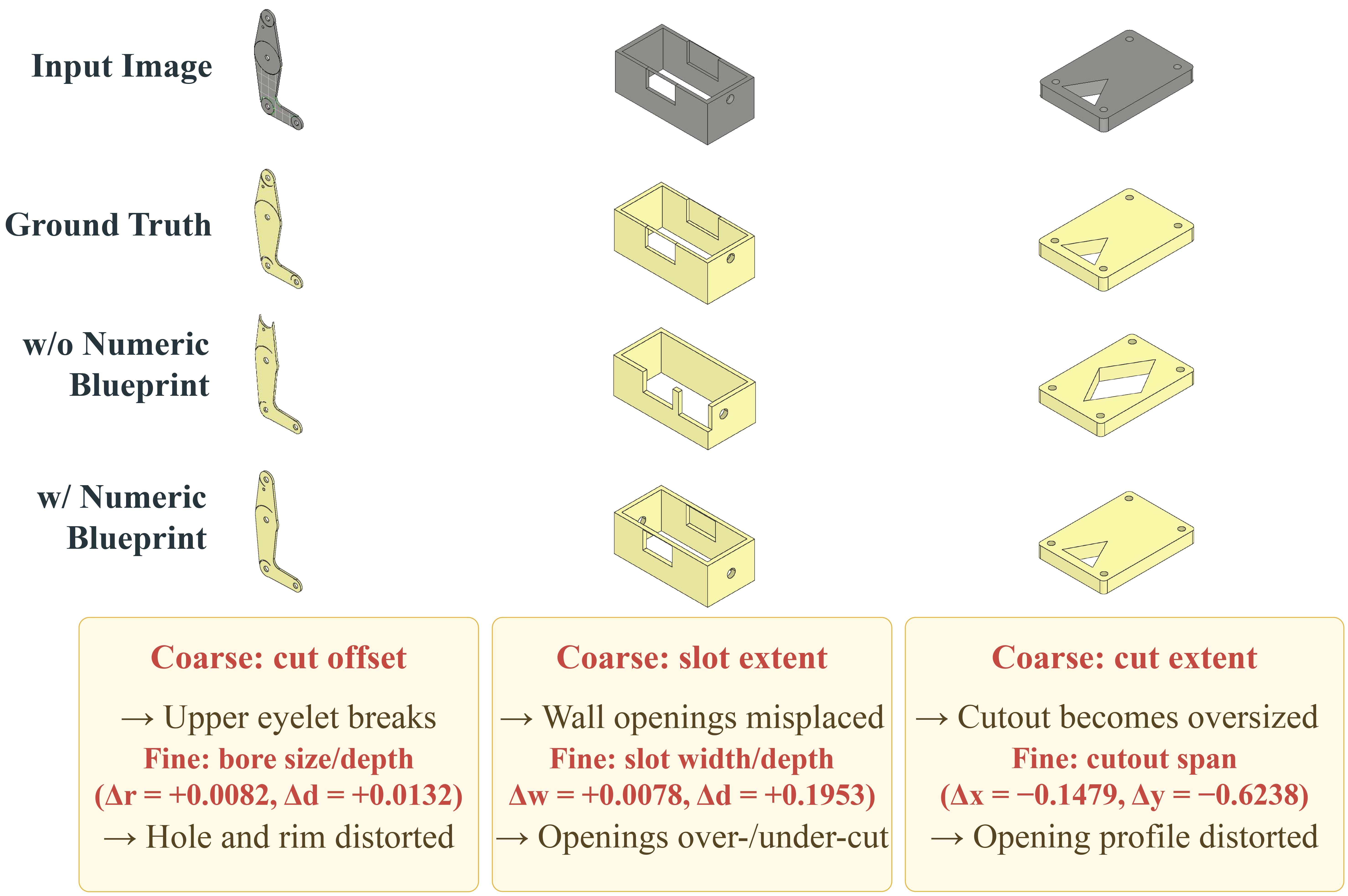}
	\caption{\textbf{Structural errors caused by missing
			spatial numerical planning.}
		Without Numeric Blueprint, coarse placement or
		extent errors can cause missing cuts, truncated posts,
		and misplaced openings; the blueprint guides the
		corresponding construction parameters.}
	\label{fig:blueprint_structure}
\end{figure}

\textbf{Coarse structure and numerical detail.}
Figure~\ref{fig:blueprint_structure} visualizes
errors that appear structural but arise from
inconsistent spatial planning.
In the third example, without Numeric Blueprint, an incorrect
coarse cut extent causes the intended triangular opening to
become an oversized diamond-shaped cutout. By establishing
a consistent spatial reference for the cutting operation,
Numeric Blueprint restores the intended triangular profile
and guides subsequent fine-grained parameter prediction.

\begin{figure}[!htbp]
	\centering
	\includegraphics[width=\columnwidth]{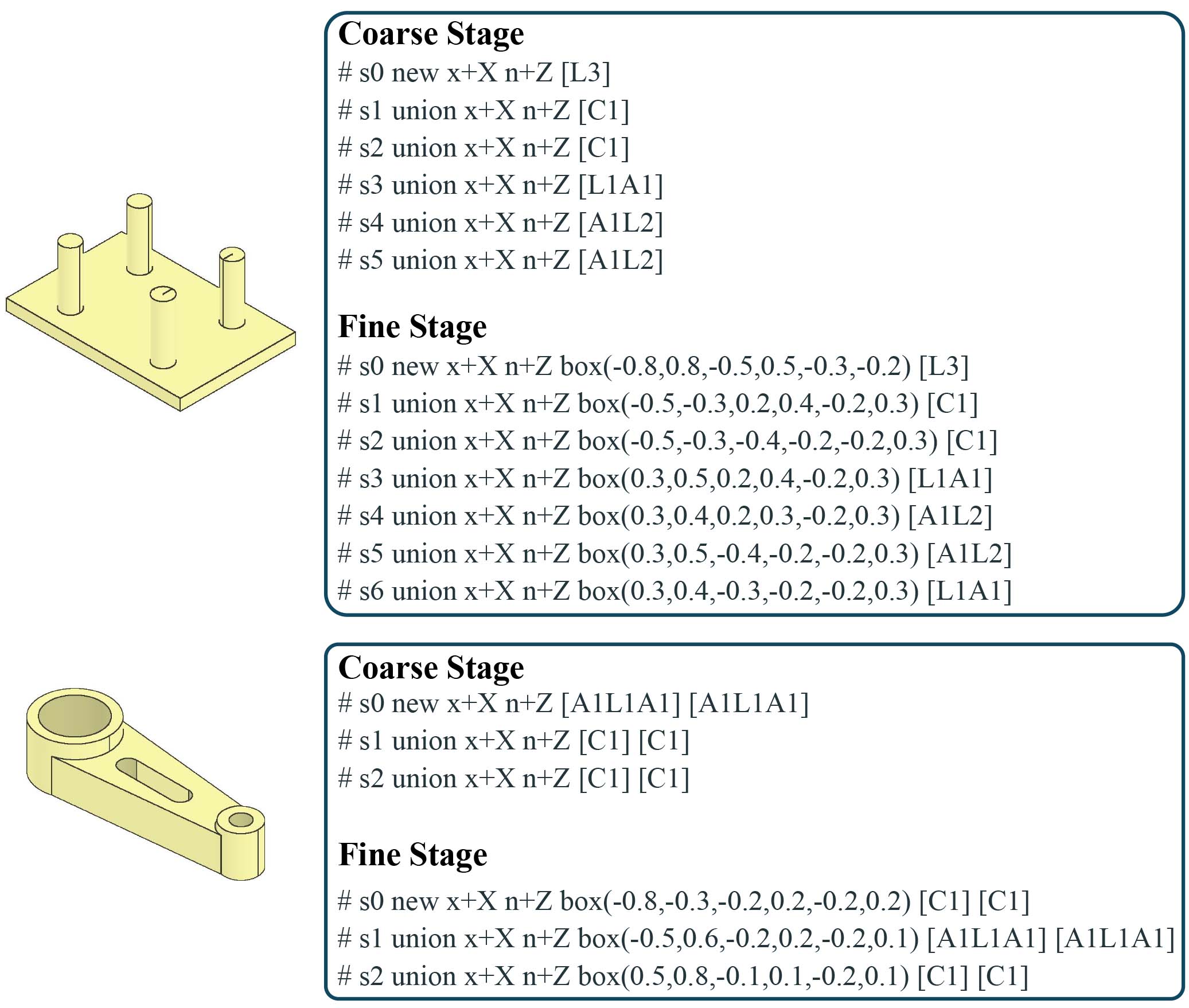}
	\caption{\textbf{From coarse construction plans to
			fine spatial blueprints.}
		Two examples show the operation-level coarse stage
		and the fine stage with explicit spatial extents
		that condition precise CAD parameter generation.
		The profile tags denote compact sketch encodings:
		{[L3]} three consecutive line segments,
		{[C1]} one circle,
		{[L1A1]} one line followed by one arc,
		{[A1L2]} one arc followed by two lines,
		{[A1L1A1]} an arc--line--arc sequence,
		and {[C1][C1]} two circular contours.}
	\label{fig:coarse_fine_text}
\end{figure}

\textbf{Coarse-to-fine planning process.}
Figure~\ref{fig:coarse_fine_text} provides two
examples of the generated planning representation.
The coarse stage establishes the construction
structure and modeling operations, while the fine
stage introduces explicit spatial extents for
individual construction steps.
This transition provides a shared spatial reference
that guides subsequent precise parameter generation.
The examples demonstrate how coarse structural
reasoning is progressively refined into spatially
grounded numerical descriptions.

\subsection{Effectiveness of Geometry-Feedback-Guided Self-Distillation}
\label{sec:exp_sd}

In Table~\ref{tab:component_ablation},
self-distillation further improves reconstruction
quality, particularly by reducing large geometric errors.

\textbf{Why geometric verification is useful.}
Although Numeric Blueprint provides explicit
spatial guidance, incorrect blueprint predictions
can still lead to geometric errors.
Our self-distillation addresses this limitation by
exploring multiple blueprint-code trajectories
and evaluating their executed geometries rather
than relying solely on token predictions.
By selecting geometrically consistent trajectories
and using them as supervision, the model learns
more reliable spatial planning and numerical predictions.
This transfers benefits of geometric verification
into the model itself, improving reconstruction
without additional test-time search.

\textbf{Beyond additional SFT.}
To distinguish the effect of verified trajectories
from additional training, we compare self-distillation
against a budget-matched baseline that continues SFT
on difficult examples.
As shown in Table~\ref{tab:component_ablation},
additional SFT fails to improve reconstruction quality,
whereas self-distillation achieves better results.
This suggests that the improvement arises from
geometry-guided selection of higher-quality construction
trajectories rather than simply increasing training
on difficult examples.
Importantly, the benefits are transferred to the model,
requiring no additional sampling or verification
at inference time.

\FloatBarrier
\section{Conclusion}
\label{sec:conclusion}

We present NumCAD, a framework for numerical reasoning in single-image parametric CAD generation. By introducing Numerical Structure-Aware Loss and Numeric Blueprint, NumCAD addresses spatial dependencies across construction steps and numerical structure within individual parameters. We further exploit executable geometric feedback to identify and distill high-quality blueprint trajectories. Experiments demonstrate the effectiveness of our approach, highlighting the importance of explicit numerical modeling for accurate geometric reconstruction. Beyond image-based reconstruction, CAD research encompasses
diverse tasks, including engineering drawing interpretation,
multi-part assembly, and interactive model editing.
Future work will explore extending numerical reasoning
to these tasks, enabling more accurate and consistent
parametric CAD modeling across different design workflows.
\FloatBarrier
{\small\setlength{\baselineskip}{10.5pt}
\bibliographystyle{ieeenat_fullname}
\bibliography{main}
}
\clearpage
\twocolumn[\begin{center}\Large\bfseries Appendix\end{center}\vspace{8pt}]

\setcounter{section}{0}
\setcounter{figure}{0}
\setcounter{table}{0}
\setcounter{equation}{0}
\renewcommand{\thesection}{S\arabic{section}}
\renewcommand{\thefigure}{S\arabic{figure}}
\renewcommand{\thetable}{S\arabic{table}}
\renewcommand{\theequation}{S\arabic{equation}}
\renewcommand{\theHsection}{supp.\arabic{section}}
\renewcommand{\theHfigure}{supp.\arabic{figure}}
\renewcommand{\theHtable}{supp.\arabic{table}}
\renewcommand{\theHequation}{supp.\arabic{equation}}


\raggedbottom
\captionsetup{hypcap=false}
\setcounter{dbltopnumber}{3}
\renewcommand{\dbltopfraction}{0.85}
\renewcommand{\dblfloatpagefraction}{0.55}
\renewcommand{\textfraction}{0.08}

\section{Geometric Error Contribution of Structural Errors}
\label{sec:supp_error}
Structural errors are a major source of CAD reconstruction error, but an incorrect structure need not originate from an incorrect modeling operation. To characterize the concentration of geometric errors, we analyze the predictions of a Plain SFT InternVL3-8B model on DeepCAD. Valid predictions are partitioned according to whether they exhibit structural errors, considering modeling operations, sketch profiles, orientations, and topological properties.
Let $\mathcal V$ denote the valid predictions and $\mathcal E\subseteq\mathcal V$ those with structural errors. We measure their contribution to the total CD as
\begin{equation}
 r_{\mathrm{CD}}=\frac{\sum_{i\in\mathcal E}\mathrm{CD}_i}{\sum_{i\in\mathcal V}\mathrm{CD}_i}.
\end{equation}
\par\medskip
\noindent\begin{minipage}{\columnwidth}
\centering
\small
\captionof{table}{Contribution of structural errors to total CD on DeepCAD (InternVL3-8B, 3 epochs). VSR: valid solid ratio.}
\label{tab:supp_err}
\setlength{\tabcolsep}{0pt}
\renewcommand{\arraystretch}{1.1}
\begin{tabular}{@{}llll@{}}
\toprule
\parbox[c]{0.250\linewidth}{\centering\strut \shortstack{CD Mean\\$\downarrow$}\strut} & \parbox[c]{0.220\linewidth}{\centering\strut \shortstack{VSR (\%)\\$\uparrow$}\strut} & \parbox[c]{0.250\linewidth}{\centering\strut \shortstack{Structural\\errors (\%)}\strut} & \parbox[c]{0.280\linewidth}{\centering\strut \shortstack{CD contribution\\(\%)}\strut} \\
\midrule
\parbox[c]{0.250\linewidth}{\centering\strut 3.7717\strut} & \parbox[c]{0.220\linewidth}{\centering\strut 98.90\strut} & \parbox[c]{0.250\linewidth}{\centering\strut 37.71\strut} & \parbox[c]{0.280\linewidth}{\centering\strut 90.15\strut} \\
\bottomrule
\end{tabular}
\end{minipage}\par\medskip
As shown in Table~\ref{tab:supp_err}, structural errors occur in 37.71\% of valid predictions yet account for 90.15\% of their cumulative CD. The bootstrap 95\% confidence intervals for these two proportions are 36.55--38.80\% and 88.32--91.77\%, respectively. This concentration motivates examining the numerical causes of structural discrepancies, particularly when the modeling operations themselves are correct.

\section{Controlled Replacement: Discrete Structure vs. Coarse Spatial Layout}
\label{sec:supp_replacement}
To investigate whether correcting modeling operations suffices to recover accurate geometry, we conduct the controlled replacement study discussed in the Introduction of the main paper. We use an InternVL3-8B model capable of generating Numeric Blueprints and progressively provide ground-truth (GT) construction information while leaving precise numerical parameter generation to the model.

\subsection{Experimental setup}
Following Sec.~3.2 of the main paper, we canonicalize the GT program using the center of the reference solid's axis-aligned bounding box and rescale its longest side to 1.5. We then extract the step-wise Numeric Blueprint. Each construction step is represented by $(o_t,u_t,n_t,q_t,b_t)$, where the first four fields describe the discrete construction structure and $b_t$ specifies its coarse spatial extent in the shared world coordinate system.
\par\medskip
\noindent\begin{minipage}{\columnwidth}
\centering
\small
\captionof{table}{Controlled replacement conditions. R: Plain SFT reference; A: unconstrained generation; B: GT discrete structure; C: GT Numeric Blueprint. A--C use the same checkpoint.}
\label{tab:supp_conditions}
\setlength{\tabcolsep}{3pt}
\renewcommand{\arraystretch}{1.1}
\begin{tabular}{@{}lll@{}}
\toprule
\parbox[t]{0.09\linewidth}{\raggedright\strut Cond.\strut} & \parbox[t]{0.45\linewidth}{\raggedright\strut GT information\strut} & \parbox[t]{0.39\linewidth}{\raggedright\strut Model predictions\strut} \\
\midrule
\parbox[t]{0.09\linewidth}{\raggedright\strut R\strut} & \parbox[t]{0.45\linewidth}{\raggedright\strut None\strut} & \parbox[t]{0.39\linewidth}{\raggedright\strut Complete CAD program\strut} \\
\parbox[t]{0.09\linewidth}{\raggedright\strut A\strut} & \parbox[t]{0.45\linewidth}{\raggedright\strut None\strut} & \parbox[t]{0.39\linewidth}{\raggedright\strut Blueprint and precise code\strut} \\
\parbox[t]{0.09\linewidth}{\raggedright\strut B\strut} & \parbox[t]{0.45\linewidth}{\raggedright\strut Step count, Boolean operations, workplane $x$-axis and normal, sketch primitive sequence\strut} & \parbox[t]{0.39\linewidth}{\raggedright\strut Step-wise coarse boxes and precise code\strut} \\
\parbox[t]{0.09\linewidth}{\raggedright\strut C\strut} & \parbox[t]{0.45\linewidth}{\raggedright\strut All fields in B plus step-wise world-coordinate boxes rounded to one decimal place\strut} & \parbox[t]{0.39\linewidth}{\raggedright\strut Precise CAD code\strut} \\
\bottomrule
\end{tabular}
\end{minipage}\par\medskip
Condition A freely generates both the blueprint and code. Condition B supplies the GT step count, composition operations, workplane directions, and sketch primitive sequences, while the six coordinates of each coarse spatial box remain model predictions. Condition C additionally supplies the GT coarse boxes, rounded to one decimal place. The model generates the precise program in all three conditions; workplane origins, profile coordinates, radii, and extrusion depths are not replaced with GT values. We also report a separate Plain SFT reference.

All controlled conditions use the same checkpoint, single-image input, prompt, and greedy decoding strategy, with a total blueprint--code generation budget of 4096 tokens. CD follows the main paper's bounding-box-normalized evaluation with 8192 surface samples and is computed over valid outputs. Malformed coarse boxes in condition B are counted as invalid.
\subsection{Results}
\par\medskip
\noindent\begin{minipage}{\columnwidth}
\centering
\small
\captionof{table}{Controlled replacement results on DeepCAD with InternVL3-8B (CD $\times10^3$).}
\label{tab:supp_replacement}
\setlength{\tabcolsep}{0pt}
\renewcommand{\arraystretch}{1.1}
\begin{tabular}{@{}lll@{}}
\toprule
\parbox[c]{0.500\linewidth}{\raggedright\strut Condition\strut} & \parbox[c]{0.250\linewidth}{\centering\strut CD Mean $\downarrow$\strut} & \parbox[c]{0.250\linewidth}{\centering\strut CD Median $\downarrow$\strut} \\
\midrule
\parbox[c]{0.500\linewidth}{\raggedright\strut Plain SFT (reference)\strut} & \parbox[c]{0.250\linewidth}{\centering\strut 3.7717\strut} & \parbox[c]{0.250\linewidth}{\centering\strut 0.2610\strut} \\
\parbox[c]{0.500\linewidth}{\raggedright\strut A: Unconstrained\strut} & \parbox[c]{0.250\linewidth}{\centering\strut 2.2502\strut} & \parbox[c]{0.250\linewidth}{\centering\strut 0.2310\strut} \\
\parbox[c]{0.500\linewidth}{\raggedright\strut B: GT discrete structure\strut} & \parbox[c]{0.250\linewidth}{\centering\strut 2.2656\strut} & \parbox[c]{0.250\linewidth}{\centering\strut 0.2238\strut} \\
\parbox[c]{0.500\linewidth}{\raggedright\strut C: GT Numeric Blueprint\strut} & \parbox[c]{0.250\linewidth}{\centering\strut 0.9031\strut} & \parbox[c]{0.250\linewidth}{\centering\strut 0.1958\strut} \\
\bottomrule
\end{tabular}
\end{minipage}\par\medskip
Over valid predictions, providing the GT discrete construction structure changes mean CD only from 2.2502 to 2.2656, with similarly small changes in median CD. In contrast, providing the GT coarse spatial layout reduces mean CD to 0.9031, a 59.9\% reduction relative to unconstrained generation, and median CD to 0.1958. These results distinguish knowing which operations to perform from knowing where and over what spatial extent they should act. The coarse boxes establish a shared geometric reference for coordinating parameters distributed across workplanes, sketches, and extrusions. The improvement is obtained without supplying precise GT numerical values, supporting the role of Numeric Blueprint in coarse-to-fine numerical reasoning.

\section{Geometric Diagnosis of an Invalid Fusion360 Program}
\label{sec:supp_invalid}
As discussed in Sec.~4.2 of the main paper, some programs counted as invalid on Fusion360 nevertheless capture the intended construction and substantial portions of the target geometry. We inspect a representative single-image prediction to localize its execution failure. The target is a disk with a concentric blind recess on its rear face (Fig.~\ref{fig:supp_invalid}).
\par\medskip\noindent\begin{minipage}{\columnwidth}
\centering
\includegraphics[width=.42\columnwidth]{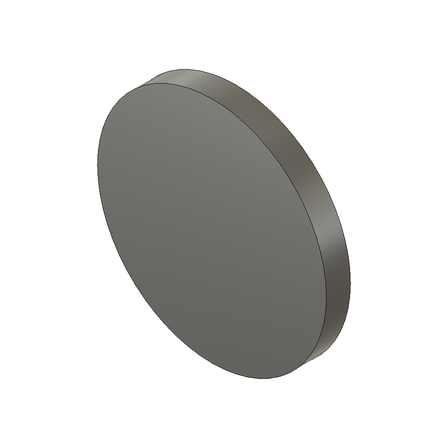}
\captionof{figure}{Input image.}
\label{fig:supp_invalid}
\end{minipage}\par\medskip

\par\medskip
\noindent\begin{minipage}{\columnwidth}
\centering
\footnotesize
\captionof{table}{Step-wise diagnosis of the invalid Fusion360 program. Dimensional comparisons use outer-diameter alignment.}
\label{tab:supp_invalid}
\setlength{\tabcolsep}{3pt}
\renewcommand{\arraystretch}{1.1}
\begin{tabular}{@{}ll@{}}
\toprule
\parbox[t]{0.47\linewidth}{\raggedright\strut Code lines / predicted Python\strut} & \parbox[t]{0.49\linewidth}{\raggedright\strut GT STEP / executed geometry\strut} \\
\midrule
\parbox[t]{0.47\linewidth}{\raggedright\strut \textbf{L6--10}\newline \texttt{circle(0.7500)}\newline\texttt{extrude(0.1578)}\newline\texttt{solid = solid0}\strut} & \parbox[t]{0.49\linewidth}{\raggedright\strut \textit{GT:} Outer radius 47.5; total thickness 10.\newline\textit{Executed:} Aligned radius 47.5; thickness 9.994.\strut} \\
\parbox[t]{0.47\linewidth}{\raggedright\strut \textbf{L11--15}\newline \texttt{circle(0.6237)}\newline\texttt{extrude(0.0789)}\newline\texttt{solid =}\newline\texttt{solid.cut(solid1)}\strut} & \parbox[t]{0.49\linewidth}{\raggedright\strut \textit{GT:} Rear recess radius 39.5; depth about 5.\newline\textit{Executed:} Radius 39.501; depth 4.997; location matches GT.\strut} \\
\parbox[t]{0.47\linewidth}{\raggedright\strut \textbf{L16--20}\newline \texttt{threePointArc(}\newline\texttt{(0.0395,0.1184),}\newline\texttt{(0.0789,0.1578))}\newline\texttt{solid =}\newline\texttt{solid.union(solid2)}\strut} & \parbox[t]{0.49\linewidth}{\raggedright\strut \textit{GT:} Local curved and planar features.\newline\textit{Executed:} Start, intermediate, and end points are collinear. Arc construction fails; union is not executed.\strut} \\
\bottomrule
\end{tabular}
\end{minipage}\par\medskip
The first two steps construct the main disk and rear recess. After aligning the outer diameter, the predicted disk thickness (9.994), recess radius (39.501), and recess depth (4.997) closely agree with the corresponding GT dimensions (10, 39.5, and approximately 5). Execution fails in the third step because the three points defining an arc are collinear. Thus, the failure is localized to a degenerate numerical configuration rather than the principal dimensions of the disk. A single local numerical inconsistency can therefore invalidate an otherwise geometrically plausible construction, illustrating why IR alone does not characterize the geometric accuracy of the recovered features.

\section{Geometry-Feedback-Guided Self-Distillation}
\label{sec:supp_sd}
Numeric Blueprint establishes a spatial reference before precise code generation, but predicted blueprints and their corresponding parameters can still be inconsistent. We analyze how executable geometric verification selects more reliable on-policy construction trajectories, focusing on both the quality of selected geometry and the spatial coordination between numerical parameters.
\subsection{Candidate filtering and weighting}
For this additional analysis, we start from a Qwen3-VL-8B model trained on the combined datasets for two epochs. We sample $K=4$ blueprints to facilitate detailed candidate inspection and greedily generate a program conditioned on each blueprint.

Following Sec.~3.3 of the main paper, challenging examples are identified by greedy execution/scoring failure, approximate CD (aCD) above 0.5, or silhouette IoU below 0.95. A candidate must be scorable and satisfy $\mathrm{aCD}_k\leq2.18$. The training-time combined score is
\begin{equation}
\begin{aligned}
 s_k={}&S(I,C^{(k)})+\frac{0.1}{1+\mathrm{aCD}_k/40}\\
 &-0.05\,\mathbf{1}[\text{inconsistent}],
\end{aligned}
 \label{eq:supp_score}
\end{equation}
where $S$ is the silhouette IoU in Eq.~(7) of the main paper and the indicator penalizes blueprint--code inconsistency. Here aCD is a bounding-box-normalized approximate CD ($\times10^3$) computed using 2048 surface samples. Scorability is established by execution, rendering, and sampling checks. A training example is retained when the best eligible candidate improves upon its greedy score by more than 0.02. For the eligible set $\mathcal A(I)$, Eq.~(9) of the main paper assigns temperature-normalized weights,
\begin{equation}
 w_k=\frac{\exp(s_k/\tau)}{\sum_{j\in\mathcal A(I)}\exp(s_j/\tau)},\quad \tau=0.03.
\end{equation}
Each eligible trajectory is repeated $\operatorname{round}(3w_k)$ times, and a GT blueprint--program pair is added as a supervision anchor. The auxiliary GT-dependent aCD is used only for offline training-set filtering. The distilled model retains single-pass inference without additional sampling or verification.

\subsection{Geometry, plan consistency, and topology}
We compare the greedy trajectory, the minimum-aCD oracle over four candidates, and the highest-scoring eligible trajectory under the full rule on retained DeepCAD training examples. GT sequence matching considers the number of construction steps, Boolean operations, direction-axis labels, and sketch primitive sequences. Blueprint--code agreement additionally checks the coarse spatial boxes against those obtained by executing the generated program. aCD is averaged over scorable predictions; unscorable predictions receive zero silhouette IoU.
\par\medskip
\noindent\begin{minipage}{\columnwidth}
\centering
\small
\captionof{table}{Geometric quality and blueprint--code agreement on retained DeepCAD training examples. A: greedy; B: min-aCD oracle (4 candidates); C: full rule (best eligible). GT seq.: GT sequence match; Plan agr.: blueprint--code agreement.}
\label{tab:supp_selection}
\setlength{\tabcolsep}{0pt}
\renewcommand{\arraystretch}{1.1}
\begin{tabular}{@{}llllll@{}}
\toprule
\parbox[c]{0.130\linewidth}{\raggedright\strut Rule\strut} & \parbox[c]{0.170\linewidth}{\centering\strut \shortstack{Scorable\\(\%)}\strut} & \parbox[c]{0.170\linewidth}{\centering\strut \shortstack{GT seq.\\(\%)}\strut} & \parbox[c]{0.170\linewidth}{\centering\strut \shortstack{Plan agr.\\(\%)}\strut} & \parbox[c]{0.180\linewidth}{\centering\strut \shortstack{aCD\\Mean $\downarrow$}\strut} & \parbox[c]{0.180\linewidth}{\centering\strut \shortstack{Sil. IoU\\(\%)}\strut} \\
\midrule
\parbox[c]{0.130\linewidth}{\raggedright\strut A\strut} & \parbox[c]{0.170\linewidth}{\centering\strut 94.83\strut} & \parbox[c]{0.170\linewidth}{\centering\strut 21.78\strut} & \parbox[c]{0.170\linewidth}{\centering\strut 44.26\strut} & \parbox[c]{0.180\linewidth}{\centering\strut 4.1024\strut} & \parbox[c]{0.180\linewidth}{\centering\strut 77.43\strut} \\
\parbox[c]{0.130\linewidth}{\raggedright\strut B\strut} & \parbox[c]{0.170\linewidth}{\centering\strut 100.00\strut} & \parbox[c]{0.170\linewidth}{\centering\strut 24.35\strut} & \parbox[c]{0.170\linewidth}{\centering\strut 60.14\strut} & \parbox[c]{0.180\linewidth}{\centering\strut 0.6031\strut} & \parbox[c]{0.180\linewidth}{\centering\strut 91.53\strut} \\
\parbox[c]{0.130\linewidth}{\raggedright\strut C\strut} & \parbox[c]{0.170\linewidth}{\centering\strut 100.00\strut} & \parbox[c]{0.170\linewidth}{\centering\strut 20.42\strut} & \parbox[c]{0.170\linewidth}{\centering\strut 76.82\strut} & \parbox[c]{0.180\linewidth}{\centering\strut 0.6769\strut} & \parbox[c]{0.180\linewidth}{\centering\strut 92.50\strut} \\
\bottomrule
\end{tabular}
\end{minipage}\par\medskip
The full rule increases silhouette IoU from 77.43\% to 92.50\% and blueprint--code agreement from 44.26\% to 76.82\%. On paired scorable examples, mean aCD decreases from 4.1024 to 0.6738 (83.6\%; bootstrap 95\% CI for the difference: $-3.7442$ to $-3.1404$). The aggregate aCD in Table~\ref{tab:supp_selection} uses all scorable predictions for each selection strategy and is therefore distinct from the paired estimate. Despite the improvement in geometry, exact GT sequence matching decreases slightly. This suggests that accurate geometry can be recovered through construction trajectories other than the annotated one.
\par\medskip
\noindent\begin{minipage}{\columnwidth}
\centering
\small
\captionof{table}{Strict B-rep validity and topology on a randomly sampled subset of retained examples. A: greedy; B: min-aCD oracle (4 candidates); C: full rule (best eligible).}
\label{tab:supp_topology}
\setlength{\tabcolsep}{0pt}
\renewcommand{\arraystretch}{1.1}
\begin{tabular}{@{}llll@{}}
\toprule
\parbox[c]{0.160\linewidth}{\raggedright\strut Rule\strut} & \parbox[c]{0.280\linewidth}{\centering\strut \shortstack{Strict B-rep\\valid (\%)}\strut} & \parbox[c]{0.280\linewidth}{\centering\strut \shortstack{Watertight\\comparison (\%)}\strut} & \parbox[c]{0.280\linewidth}{\centering\strut \shortstack{Topology\\match (\%)}\strut} \\
\midrule
\parbox[c]{0.160\linewidth}{\raggedright\strut A\strut} & \parbox[c]{0.280\linewidth}{\centering\strut 79.69\strut} & \parbox[c]{0.280\linewidth}{\centering\strut 80.54\strut} & \parbox[c]{0.280\linewidth}{\centering\strut 49.77\strut} \\
\parbox[c]{0.160\linewidth}{\raggedright\strut B\strut} & \parbox[c]{0.280\linewidth}{\centering\strut 87.89\strut} & \parbox[c]{0.280\linewidth}{\centering\strut 90.05\strut} & \parbox[c]{0.280\linewidth}{\centering\strut 57.92\strut} \\
\parbox[c]{0.160\linewidth}{\raggedright\strut C\strut} & \parbox[c]{0.280\linewidth}{\centering\strut 89.84\strut} & \parbox[c]{0.280\linewidth}{\centering\strut 90.05\strut} & \parbox[c]{0.280\linewidth}{\centering\strut 54.75\strut} \\
\bottomrule
\end{tabular}
\end{minipage}\par\medskip
On a randomly sampled subset, we additionally check strict boundary representation (B-rep) validity and topology. The topology signature comprises the solid count, the number of connected mesh components, and the Euler characteristic; topology matching is evaluated on examples with strictly valid, watertight GT geometry. The full rule improves strict B-rep validity from 79.69\% to 89.84\%. Topology matching increases by 4.98 percentage points (95\% CI: $-1.81$ to $12.22$), suggesting a positive trend rather than a definitive improvement. The min-aCD oracle attains higher topology matching than the full rule, highlighting that the full score balances several complementary properties of a construction trajectory.
\par\medskip
\noindent\begin{minipage}{\columnwidth}
\centering
\small
\captionof{table}{Numerical errors on paired examples with matching GT discrete construction sequences.}
\label{tab:supp_mae}
\setlength{\tabcolsep}{3pt}
\renewcommand{\arraystretch}{1.1}
\begin{tabular}{@{}lrr@{}}
\toprule
\parbox[t]{0.49\linewidth}{\raggedright\strut Metric\strut} & \parbox[t]{0.23\linewidth}{\centering\strut Greedy\strut} & \parbox[t]{0.23\linewidth}{\centering\strut Full rule\strut} \\
\midrule
\parbox[t]{0.49\linewidth}{\raggedright\strut Precise world-box MAE\strut} & \parbox[t]{0.23\linewidth}{\centering\strut 0.06358\strut} & \parbox[t]{0.23\linewidth}{\centering\strut 0.06834\strut} \\
\parbox[t]{0.49\linewidth}{\raggedright\strut Role-aligned code parameter MAE\strut} & \parbox[t]{0.23\linewidth}{\centering\strut 0.05352\strut} & \parbox[t]{0.23\linewidth}{\centering\strut 0.05278\strut} \\
\bottomrule
\end{tabular}
\end{minipage}\par\medskip
We further examine numerical errors for paired trajectories whose discrete construction sequences match GT. Role-aligned code parameter MAE decreases slightly, whereas precise world-box MAE increases slightly (Table~\ref{tab:supp_mae}). Together with the aggregate geometric improvements in Table~\ref{tab:supp_selection} and the examples in Sec.~S4.4, these observations suggest that geometric accuracy depends not only on individual parameter accuracy but also on spatial coordination among parameters. This is particularly relevant to CAD, where contacts, intersections, and Boolean outcomes depend on relationships among parameters.

\subsection{Sensitivity to the candidate ranking score}
To isolate the roles of the score terms, we hold the candidate pool, scorability checks, and aCD eligibility threshold fixed, and vary only the ranking function. Table~\ref{tab:supp_ranking} shows that adding the aCD reward to silhouette IoU lowers mean aCD. Including the blueprint--code inconsistency penalty further increases agreement by 16.24 percentage points relative to IoU plus aCD, while retaining low aCD and high silhouette IoU. The full rule therefore favors trajectories in which the coarse spatial plan is realized by the generated code, rather than selecting solely by rendered appearance or a single distance metric.
\par\medskip
\noindent\begin{minipage}{\columnwidth}
\centering
\small
\captionof{table}{Offline ranking sensitivity with a fixed candidate pool and eligibility criteria. A: silhouette IoU only; B: IoU + aCD reward; C: full score with consistency penalty. Plan agr.: blueprint--code agreement; GT seq.: GT sequence match.}
\label{tab:supp_ranking}
\setlength{\tabcolsep}{0pt}
\renewcommand{\arraystretch}{1.1}
\begin{tabular}{@{}lllll@{}}
\toprule
\parbox[c]{0.130\linewidth}{\raggedright\strut Score\strut} & \parbox[c]{0.220\linewidth}{\centering\strut \shortstack{aCD\\Mean}\strut} & \parbox[c]{0.230\linewidth}{\centering\strut \shortstack{Sil. IoU\\(\%)}\strut} & \parbox[c]{0.210\linewidth}{\centering\strut \shortstack{Plan agr.\\(\%)}\strut} & \parbox[c]{0.210\linewidth}{\centering\strut \shortstack{GT seq.\\(\%)}\strut} \\
\midrule
\parbox[c]{0.130\linewidth}{\raggedright\strut A\strut} & \parbox[c]{0.220\linewidth}{\centering\strut 0.6839\strut} & \parbox[c]{0.230\linewidth}{\centering\strut 92.68\strut} & \parbox[c]{0.210\linewidth}{\centering\strut 60.31\strut} & \parbox[c]{0.210\linewidth}{\centering\strut 20.21\strut} \\
\parbox[c]{0.130\linewidth}{\raggedright\strut B\strut} & \parbox[c]{0.220\linewidth}{\centering\strut 0.6666\strut} & \parbox[c]{0.230\linewidth}{\centering\strut 92.68\strut} & \parbox[c]{0.210\linewidth}{\centering\strut 60.58\strut} & \parbox[c]{0.210\linewidth}{\centering\strut 20.78\strut} \\
\parbox[c]{0.130\linewidth}{\raggedright\strut C\strut} & \parbox[c]{0.220\linewidth}{\centering\strut 0.6769\strut} & \parbox[c]{0.230\linewidth}{\centering\strut 92.50\strut} & \parbox[c]{0.210\linewidth}{\centering\strut 76.82\strut} & \parbox[c]{0.210\linewidth}{\centering\strut 20.42\strut} \\
\bottomrule
\end{tabular}
\end{minipage}\par\medskip

\subsection{Structural repair through numerical coordination}
We examine five representative examples in which the GT, greedy, and selected programs share the same Python abstract syntax tree after normalizing numerical constants. This controls for program structure and illustrates how numerical variations affect the executed geometry. In the following figures, green frames and stars denote the highest-scoring eligible candidate. Candidates that do not satisfy the eligibility criteria receive zero weight. The candidate tables give training-time scores and weights; the parameter tables compare executed geometry and precise numerical values. Figure~\ref{fig:supp_summary} summarizes the resulting structural repairs.
\par\medskip\noindent\begin{minipage}{\columnwidth}
\centering
\includegraphics[width=\linewidth,keepaspectratio]{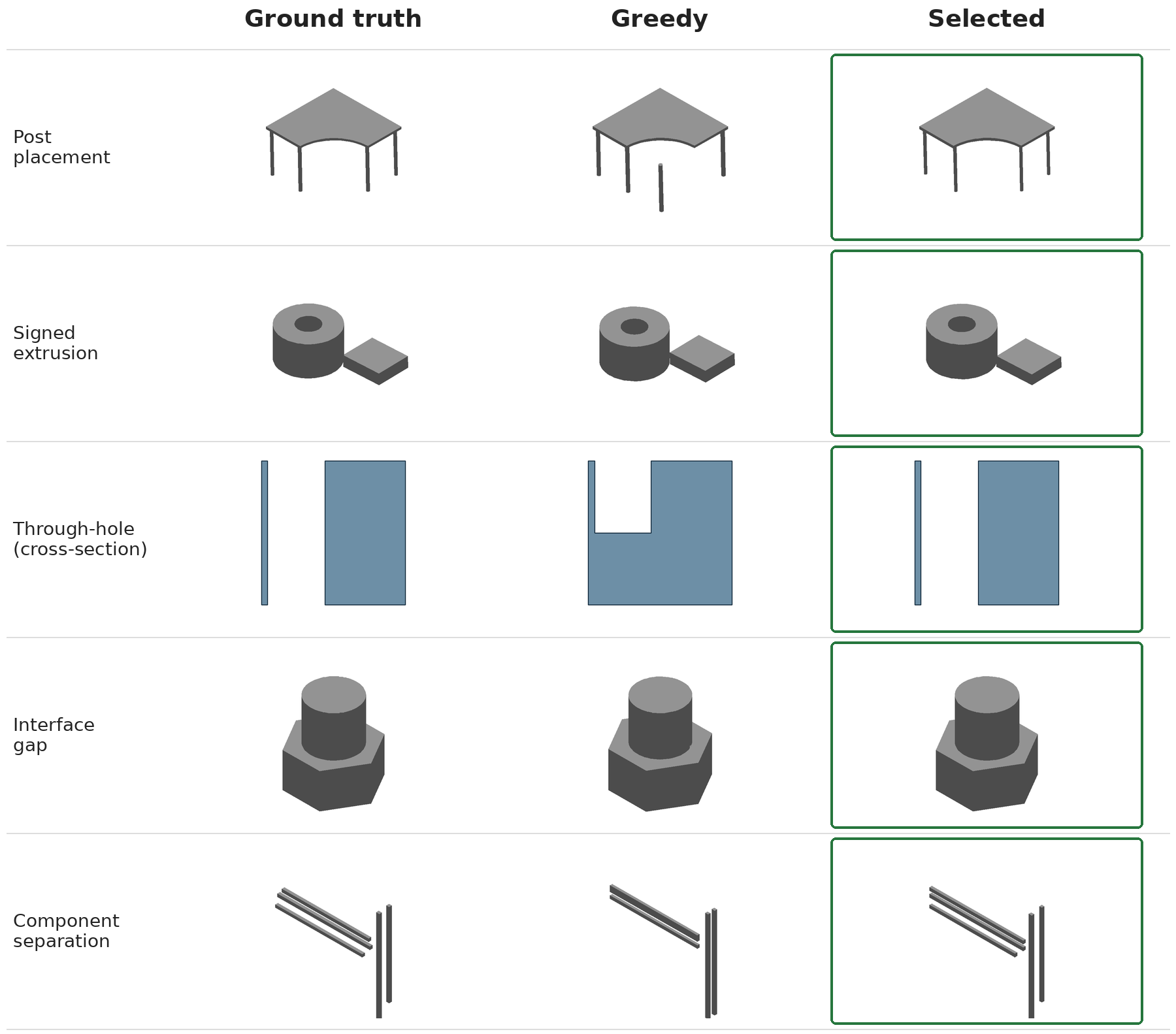}
\captionof{figure}{Summary of numerical repairs under fixed program structure. From top to bottom: post placement, signed extrusion, cut extent, interface alignment, and component separation. The cross-sections in the through-hole example reveal the hidden hole bottom. Green frames mark selected trajectories.}
\label{fig:supp_summary}
\end{minipage}\par\medskip

\subsubsection{Post placement and connectivity}
\label{sec:supp_post}
The greedy program places the post beside the right notch outside its intended location. Although it uses the correct union operation, the offset leaves two solids. The selected trajectory moves the post origin from $(0.6641,-0.6875,0.4140)$ to $(0.6483,0.0780,0.4140)$, close to the GT spatial location, and restores a single solid and the GT Euler characteristic. Corresponding posts are matched by spatial role. Candidate 3 receives the largest distillation weight, illustrating how geometry feedback selects a coherent spatial layout even when individual dimensions are not identical to GT.
\par\medskip\noindent\begin{minipage}{\columnwidth}\centering
\includegraphics[width=\linewidth,keepaspectratio]{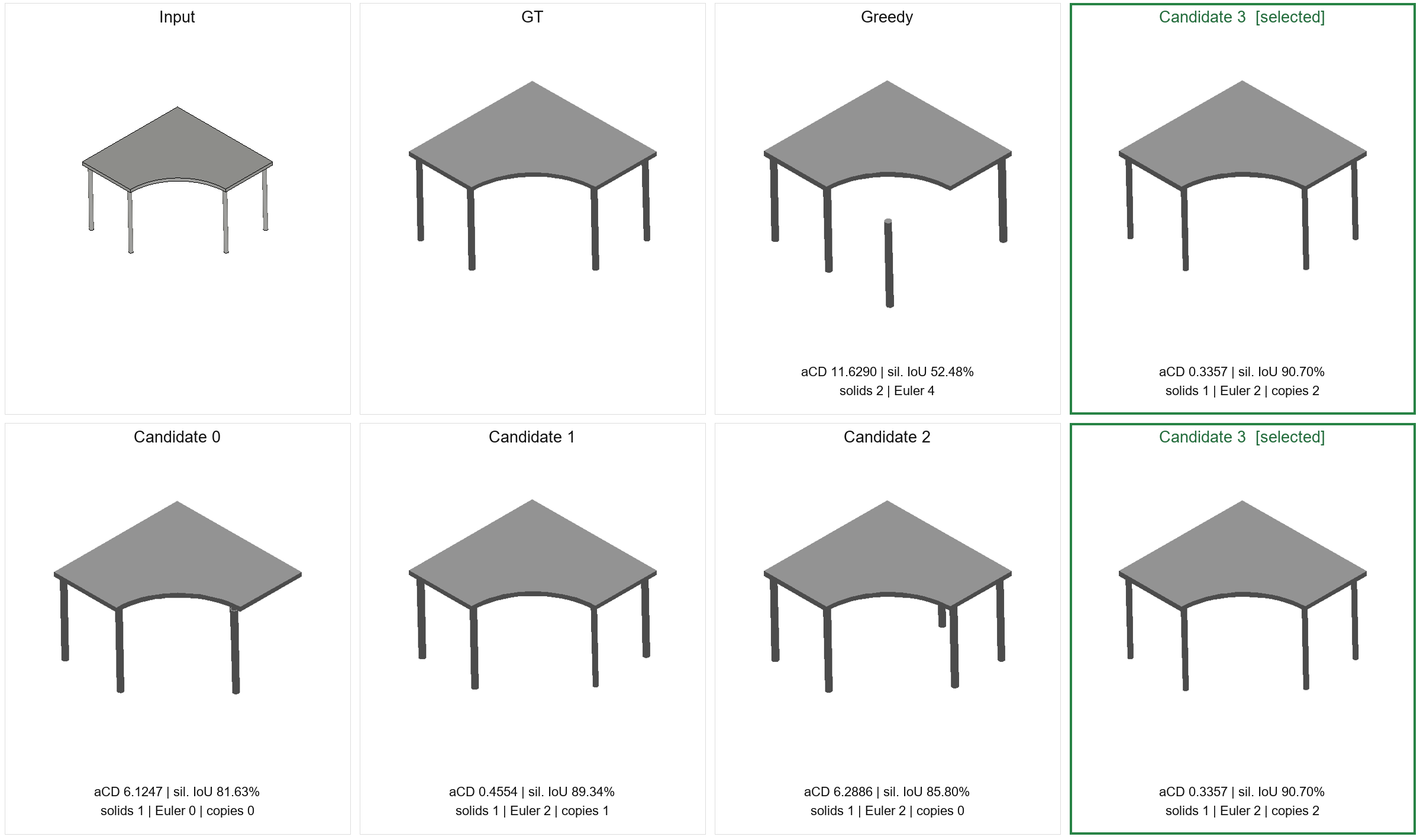}
\captionof{figure}{Post-placement repair. (\texttt{deepcad\_8947\_0}) The selected candidate restores contact between the post and the main panel.}\label{fig:supp_post}
\end{minipage}\par\medskip
\noindent\begin{minipage}{\columnwidth}
\centering
\small
\captionof{table}{Candidate scores and distillation weights. $\star$: selected candidate.}
\label{tab:supp_case1_scores}
\setlength{\tabcolsep}{0pt}
\renewcommand{\arraystretch}{1.1}
\begin{tabular}{@{}lllll@{}}
\toprule
\parbox[c]{0.280\linewidth}{\raggedright\strut Candidate\strut} & \parbox[c]{0.180\linewidth}{\centering\strut aCD\strut} & \parbox[c]{0.180\linewidth}{\centering\strut \shortstack{Sil. IoU\\(\%)}\strut} & \parbox[c]{0.180\linewidth}{\centering\strut $s_k$\strut} & \parbox[c]{0.180\linewidth}{\centering\strut $w_k$\strut} \\
\midrule
\parbox[c]{0.280\linewidth}{\raggedright\strut Greedy\strut} & \parbox[c]{0.180\linewidth}{\centering\strut 11.6290\strut} & \parbox[c]{0.180\linewidth}{\centering\strut 52.48\strut} & \parbox[c]{0.180\linewidth}{\centering\strut 0.5522\strut} & \parbox[c]{0.180\linewidth}{\centering\strut --\strut} \\
\parbox[c]{0.280\linewidth}{\raggedright\strut Candidate 0\strut} & \parbox[c]{0.180\linewidth}{\centering\strut 6.1247\strut} & \parbox[c]{0.180\linewidth}{\centering\strut 81.63\strut} & \parbox[c]{0.180\linewidth}{\centering\strut 0.8531\strut} & \parbox[c]{0.180\linewidth}{\centering\strut 0.0000\strut} \\
\parbox[c]{0.280\linewidth}{\raggedright\strut Candidate 1\strut} & \parbox[c]{0.180\linewidth}{\centering\strut 0.4554\strut} & \parbox[c]{0.180\linewidth}{\centering\strut 89.34\strut} & \parbox[c]{0.180\linewidth}{\centering\strut 0.9923\strut} & \parbox[c]{0.180\linewidth}{\centering\strut 0.3867\strut} \\
\parbox[c]{0.280\linewidth}{\raggedright\strut Candidate 2\strut} & \parbox[c]{0.180\linewidth}{\centering\strut 6.2886\strut} & \parbox[c]{0.180\linewidth}{\centering\strut 85.80\strut} & \parbox[c]{0.180\linewidth}{\centering\strut 0.8944\strut} & \parbox[c]{0.180\linewidth}{\centering\strut 0.0000\strut} \\
\parbox[c]{0.280\linewidth}{\raggedright\strut \textbf{Candidate 3 $\star$}\strut} & \parbox[c]{0.180\linewidth}{\centering\strut \textbf{0.3357}\strut} & \parbox[c]{0.180\linewidth}{\centering\strut \textbf{90.70}\strut} & \parbox[c]{0.180\linewidth}{\centering\strut \textbf{1.0061}\strut} & \parbox[c]{0.180\linewidth}{\centering\strut \textbf{0.6133}\strut} \\
\bottomrule
\end{tabular}
\end{minipage}
\par\medskip\noindent\begin{minipage}{\columnwidth}
\centering
\footnotesize
\captionof{table}{Key numerical parameters and executed geometry. A: Post origin near right notch; B: Post radius; C: Post extrusion depth; D: Solids / Euler characteristic.}
\label{tab:supp_case1_params}
\setlength{\tabcolsep}{3pt}
\renewcommand{\arraystretch}{1.1}
\begin{tabular}{@{}lrrr@{}}
\toprule
\parbox[t]{0.08\linewidth}{\raggedright\strut ID\strut} & \parbox[t]{0.28\linewidth}{\centering\strut GT\strut} & \parbox[t]{0.28\linewidth}{\centering\strut Greedy\strut} & \parbox[t]{0.28\linewidth}{\centering\strut Selected\strut} \\
\midrule
\parbox[t]{0.08\linewidth}{\raggedright\strut A\strut} & \parbox[t]{0.28\linewidth}{\centering\strut (0.6536,\newline 0.0643,\newline 0.4123)\strut} & \parbox[t]{0.28\linewidth}{\centering\strut (0.6641,\newline -0.6875,\newline 0.4140)\strut} & \parbox[t]{0.28\linewidth}{\centering\strut (0.6483,\newline 0.0780,\newline 0.4140)\strut} \\
\parbox[t]{0.08\linewidth}{\raggedright\strut B\strut} & \parbox[t]{0.28\linewidth}{\centering\strut 0.0270\strut} & \parbox[t]{0.28\linewidth}{\centering\strut 0.0309\strut} & \parbox[t]{0.28\linewidth}{\centering\strut 0.0237\strut} \\
\parbox[t]{0.08\linewidth}{\raggedright\strut C\strut} & \parbox[t]{0.28\linewidth}{\centering\strut 0.8678\strut} & \parbox[t]{0.28\linewidth}{\centering\strut 0.8750\strut} & \parbox[t]{0.28\linewidth}{\centering\strut 0.8749\strut} \\
\parbox[t]{0.08\linewidth}{\raggedright\strut D\strut} & \parbox[t]{0.28\linewidth}{\centering\strut 1 / 2\strut} & \parbox[t]{0.28\linewidth}{\centering\strut 2 / 4\strut} & \parbox[t]{0.28\linewidth}{\centering\strut 1 / 2\strut} \\
\bottomrule
\end{tabular}
\end{minipage}
\par\medskip

\subsubsection{Signed extrusion and spatial placement}
\label{sec:supp_signed}
All three programs use \texttt{new} followed by \texttt{union}, and the second workplane normal points along $-Z$. The greedy extrusion of $-0.1827$ reverses the intended extrusion direction. Together with origin and radius errors, this leaves the ring and plate disconnected. The selected trajectory changes the signed extrusion to $+0.1799$ and corrects the spatial placement and radii, restoring one connected solid. Although Candidate 1 has the largest raw combined score, its aCD exceeds the eligibility threshold. Candidate 0 is therefore the highest-scoring eligible trajectory. The example illustrates the importance of geometric filtering in addition to silhouette agreement.
\par\medskip\noindent\begin{minipage}{\columnwidth}\centering
\includegraphics[width=\linewidth,keepaspectratio]{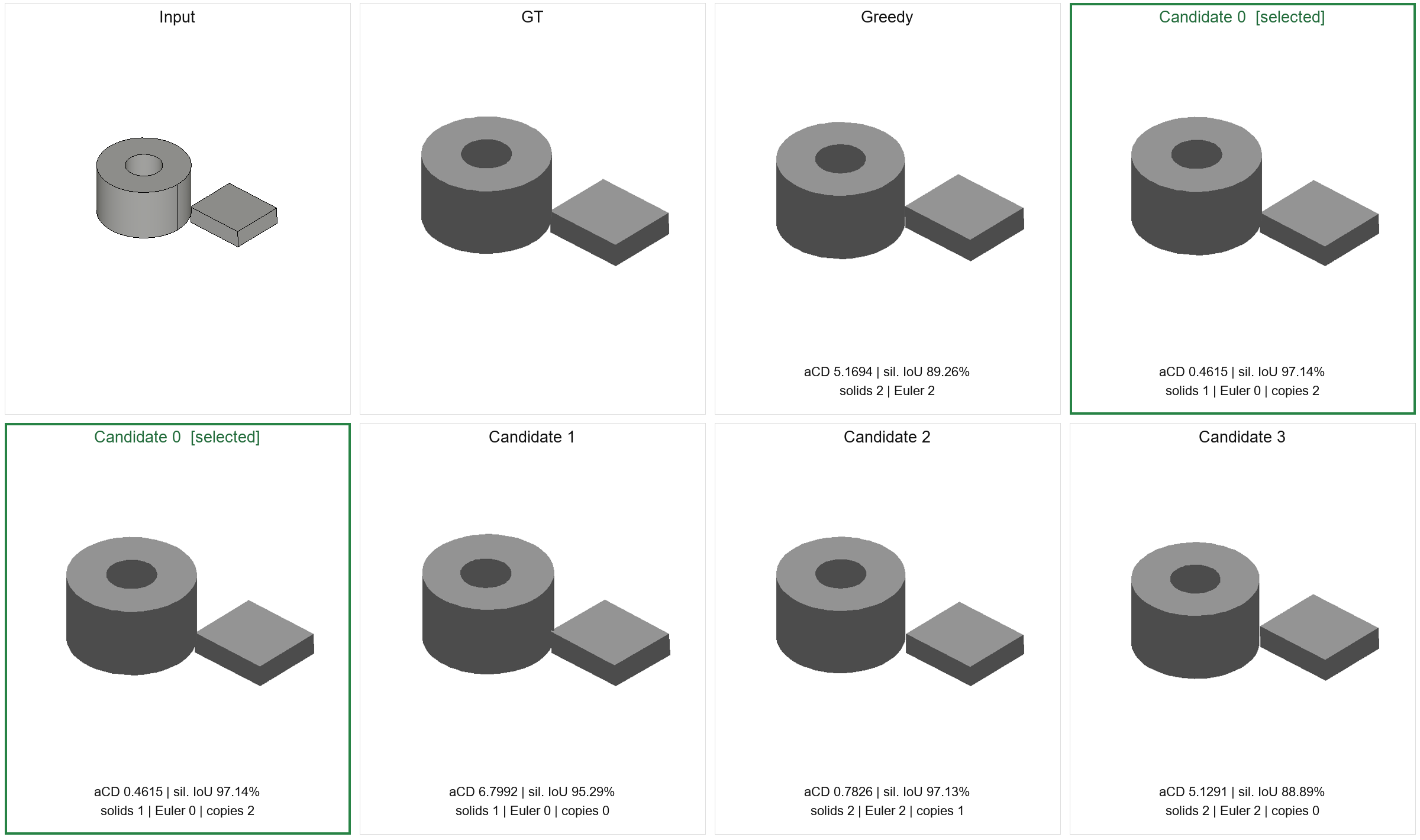}
\captionof{figure}{Repair of extrusion direction and ring placement. (\texttt{deepcad\_17290\_0})}\label{fig:supp_signed}
\end{minipage}\par\medskip
\noindent\begin{minipage}{\columnwidth}
\centering
\small
\captionof{table}{Candidate scores and distillation weights. $\star$: selected candidate.}
\label{tab:supp_case2_scores}
\setlength{\tabcolsep}{0pt}
\renewcommand{\arraystretch}{1.1}
\begin{tabular}{@{}lllll@{}}
\toprule
\parbox[c]{0.280\linewidth}{\raggedright\strut Candidate\strut} & \parbox[c]{0.180\linewidth}{\centering\strut aCD\strut} & \parbox[c]{0.180\linewidth}{\centering\strut \shortstack{Sil. IoU\\(\%)}\strut} & \parbox[c]{0.180\linewidth}{\centering\strut $s_k$\strut} & \parbox[c]{0.180\linewidth}{\centering\strut $w_k$\strut} \\
\midrule
\parbox[c]{0.280\linewidth}{\raggedright\strut Greedy\strut} & \parbox[c]{0.180\linewidth}{\centering\strut 5.1694\strut} & \parbox[c]{0.180\linewidth}{\centering\strut 89.26\strut} & \parbox[c]{0.180\linewidth}{\centering\strut 0.9312\strut} & \parbox[c]{0.180\linewidth}{\centering\strut --\strut} \\
\parbox[c]{0.280\linewidth}{\raggedright\strut \textbf{Candidate 0 $\star$}\strut} & \parbox[c]{0.180\linewidth}{\centering\strut \textbf{0.4615}\strut} & \parbox[c]{0.180\linewidth}{\centering\strut \textbf{97.14}\strut} & \parbox[c]{0.180\linewidth}{\centering\strut \textbf{1.0203}\strut} & \parbox[c]{0.180\linewidth}{\centering\strut \textbf{0.5080}\strut} \\
\parbox[c]{0.280\linewidth}{\raggedright\strut Candidate 1\strut} & \parbox[c]{0.180\linewidth}{\centering\strut 6.7992\strut} & \parbox[c]{0.180\linewidth}{\centering\strut 95.29\strut} & \parbox[c]{0.180\linewidth}{\centering\strut 1.0384\strut} & \parbox[c]{0.180\linewidth}{\centering\strut 0.0000\strut} \\
\parbox[c]{0.280\linewidth}{\raggedright\strut Candidate 2\strut} & \parbox[c]{0.180\linewidth}{\centering\strut 0.7826\strut} & \parbox[c]{0.180\linewidth}{\centering\strut 97.13\strut} & \parbox[c]{0.180\linewidth}{\centering\strut 1.0193\strut} & \parbox[c]{0.180\linewidth}{\centering\strut 0.4920\strut} \\
\parbox[c]{0.280\linewidth}{\raggedright\strut Candidate 3\strut} & \parbox[c]{0.180\linewidth}{\centering\strut 5.1291\strut} & \parbox[c]{0.180\linewidth}{\centering\strut 88.89\strut} & \parbox[c]{0.180\linewidth}{\centering\strut 0.9275\strut} & \parbox[c]{0.180\linewidth}{\centering\strut 0.0000\strut} \\
\bottomrule
\end{tabular}
\end{minipage}
\par\medskip\noindent\begin{minipage}{\columnwidth}
\centering
\footnotesize
\captionof{table}{Key numerical parameters and executed geometry. A: Step-2 workplane origin; B: Step-2 extrusion; C: Ring outer / inner radius; D: Solids / Euler characteristic.}
\label{tab:supp_case2_params}
\setlength{\tabcolsep}{3pt}
\renewcommand{\arraystretch}{1.1}
\begin{tabular}{@{}lrrr@{}}
\toprule
\parbox[t]{0.08\linewidth}{\raggedright\strut ID\strut} & \parbox[t]{0.28\linewidth}{\centering\strut GT\strut} & \parbox[t]{0.28\linewidth}{\centering\strut Greedy\strut} & \parbox[t]{0.28\linewidth}{\centering\strut Selected\strut} \\
\midrule
\parbox[t]{0.08\linewidth}{\raggedright\strut A\strut} & \parbox[t]{0.28\linewidth}{\centering\strut (0.0368,\newline 0.7332,\newline -0.1951)\strut} & \parbox[t]{0.28\linewidth}{\centering\strut (0.0819,\newline 0.6532,\newline -0.2392)\strut} & \parbox[t]{0.28\linewidth}{\centering\strut (0.0368,\newline 0.7337,\newline -0.2060)\strut} \\
\parbox[t]{0.08\linewidth}{\raggedright\strut B\strut} & \parbox[t]{0.28\linewidth}{\centering\strut +0.1950\strut} & \parbox[t]{0.28\linewidth}{\centering\strut -0.1827\strut} & \parbox[t]{0.28\linewidth}{\centering\strut +0.1799\strut} \\
\parbox[t]{0.08\linewidth}{\raggedright\strut C\strut} & \parbox[t]{0.28\linewidth}{\centering\strut 0.4978 / 0.1971\strut} & \parbox[t]{0.28\linewidth}{\centering\strut 0.4656 / 0.1859\strut} & \parbox[t]{0.28\linewidth}{\centering\strut 0.4978 / 0.1971\strut} \\
\parbox[t]{0.08\linewidth}{\raggedright\strut D\strut} & \parbox[t]{0.28\linewidth}{\centering\strut 1 / 0\strut} & \parbox[t]{0.28\linewidth}{\centering\strut 2 / 2\strut} & \parbox[t]{0.28\linewidth}{\centering\strut 1 / 0\strut} \\
\bottomrule
\end{tabular}
\end{minipage}
\par\medskip

\subsubsection{Cut extent: from a blind hole to a through-hole}
\label{sec:supp_hole}
The body spans $z\in[-0.75,0.75]$, and the cut starts at $z=0.75$. A greedy cut depth of 0.75 leaves a hole bottom at $z=0$. Candidate 2 uses a cut depth of 1.5, reaching the opposite face and recovering the through-hole. Although its depth differs from the GT value of 1.7968, both cuts satisfy the geometric condition for penetration. All candidates have the same silhouette IoU (98.74\%) from the viewpoint shown in Fig.~\ref{fig:supp_hole}. The auxiliary training-time geometric distance provides information about hidden structural errors that silhouette IoU cannot distinguish, helping the full selection rule favor the trajectory that recovers the through-hole. This illustrates both the ambiguity of single-view silhouette verification and the utility of GT geometry during offline distillation.
\par\medskip\noindent\begin{minipage}{\columnwidth}\centering
\includegraphics[width=\linewidth,keepaspectratio]{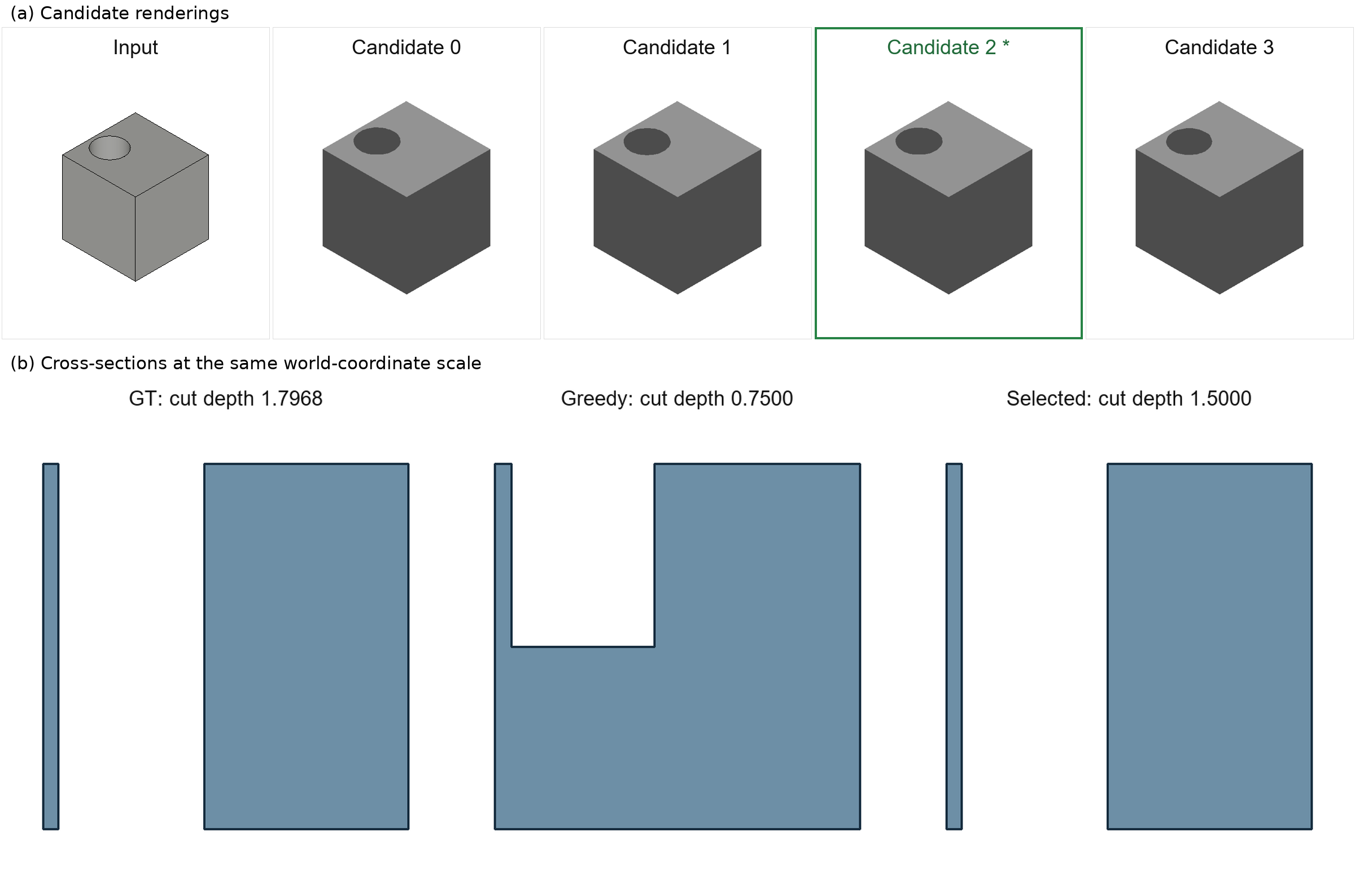}
\captionof{figure}{Through-hole repair. (\texttt{deepcad\_134297\_0}) (a) Candidate renderings. (b) Cross-sections at $y=-0.1406$ on the same world-coordinate scale. Blue denotes solid material and white denotes removed space; the greedy prediction retains a hole bottom.}\label{fig:supp_hole}
\end{minipage}\par\medskip
\noindent\begin{minipage}{\columnwidth}
\centering
\small
\captionof{table}{Candidate scores and distillation weights. $\star$: selected candidate.}
\label{tab:supp_case3_scores}
\setlength{\tabcolsep}{0pt}
\renewcommand{\arraystretch}{1.1}
\begin{tabular}{@{}lllll@{}}
\toprule
\parbox[c]{0.280\linewidth}{\raggedright\strut Candidate\strut} & \parbox[c]{0.180\linewidth}{\centering\strut aCD\strut} & \parbox[c]{0.180\linewidth}{\centering\strut \shortstack{Sil. IoU\\(\%)}\strut} & \parbox[c]{0.180\linewidth}{\centering\strut $s_k$\strut} & \parbox[c]{0.180\linewidth}{\centering\strut $w_k$\strut} \\
\midrule
\parbox[c]{0.280\linewidth}{\raggedright\strut Greedy\strut} & \parbox[c]{0.180\linewidth}{\centering\strut 3.1600\strut} & \parbox[c]{0.180\linewidth}{\centering\strut 98.74\strut} & \parbox[c]{0.180\linewidth}{\centering\strut 1.0301\strut} & \parbox[c]{0.180\linewidth}{\centering\strut --\strut} \\
\parbox[c]{0.280\linewidth}{\raggedright\strut Candidate 0\strut} & \parbox[c]{0.180\linewidth}{\centering\strut 3.0330\strut} & \parbox[c]{0.180\linewidth}{\centering\strut 98.74\strut} & \parbox[c]{0.180\linewidth}{\centering\strut 1.0804\strut} & \parbox[c]{0.180\linewidth}{\centering\strut 0.0000\strut} \\
\parbox[c]{0.280\linewidth}{\raggedright\strut Candidate 1\strut} & \parbox[c]{0.180\linewidth}{\centering\strut 1.9516\strut} & \parbox[c]{0.180\linewidth}{\centering\strut 98.74\strut} & \parbox[c]{0.180\linewidth}{\centering\strut 1.0327\strut} & \parbox[c]{0.180\linewidth}{\centering\strut 0.1431\strut} \\
\parbox[c]{0.280\linewidth}{\raggedright\strut \textbf{Candidate 2 $\star$}\strut} & \parbox[c]{0.180\linewidth}{\centering\strut \textbf{0.3870}\strut} & \parbox[c]{0.180\linewidth}{\centering\strut \textbf{98.74}\strut} & \parbox[c]{0.180\linewidth}{\centering\strut \textbf{1.0864}\strut} & \parbox[c]{0.180\linewidth}{\centering\strut \textbf{0.8569}\strut} \\
\parbox[c]{0.280\linewidth}{\raggedright\strut Candidate 3\strut} & \parbox[c]{0.180\linewidth}{\centering\strut 3.1600\strut} & \parbox[c]{0.180\linewidth}{\centering\strut 98.74\strut} & \parbox[c]{0.180\linewidth}{\centering\strut 1.0301\strut} & \parbox[c]{0.180\linewidth}{\centering\strut 0.0000\strut} \\
\bottomrule
\end{tabular}
\end{minipage}
\par\medskip\noindent\begin{minipage}{\columnwidth}
\centering
\footnotesize
\captionof{table}{Key numerical parameters and executed geometry. A: Body $z$ range; B: Signed cut extrusion; C: Lowest cutter $z$; D: Hole radius / Euler characteristic.}
\label{tab:supp_case3_params}
\setlength{\tabcolsep}{3pt}
\renewcommand{\arraystretch}{1.1}
\begin{tabular}{@{}lrrr@{}}
\toprule
\parbox[t]{0.08\linewidth}{\raggedright\strut ID\strut} & \parbox[t]{0.28\linewidth}{\centering\strut GT\strut} & \parbox[t]{0.28\linewidth}{\centering\strut Greedy\strut} & \parbox[t]{0.28\linewidth}{\centering\strut Selected\strut} \\
\midrule
\parbox[t]{0.08\linewidth}{\raggedright\strut A\strut} & \parbox[t]{0.28\linewidth}{\centering\strut [-0.75, 0.75]\strut} & \parbox[t]{0.28\linewidth}{\centering\strut [-0.75, 0.75]\strut} & \parbox[t]{0.28\linewidth}{\centering\strut [-0.75, 0.75]\strut} \\
\parbox[t]{0.08\linewidth}{\raggedright\strut B\strut} & \parbox[t]{0.28\linewidth}{\centering\strut -1.7968\strut} & \parbox[t]{0.28\linewidth}{\centering\strut -0.7500\strut} & \parbox[t]{0.28\linewidth}{\centering\strut -1.5000\strut} \\
\parbox[t]{0.08\linewidth}{\raggedright\strut C\strut} & \parbox[t]{0.28\linewidth}{\centering\strut -1.0468\strut} & \parbox[t]{0.28\linewidth}{\centering\strut 0.0000\strut} & \parbox[t]{0.28\linewidth}{\centering\strut -0.7500\strut} \\
\parbox[t]{0.08\linewidth}{\raggedright\strut D\strut} & \parbox[t]{0.28\linewidth}{\centering\strut 0.3000 / 0\strut} & \parbox[t]{0.28\linewidth}{\centering\strut 0.2938 / 2\strut} & \parbox[t]{0.28\linewidth}{\centering\strut 0.3000 / 0\strut} \\
\bottomrule
\end{tabular}
\end{minipage}
\par\medskip

\subsubsection{Small interface gaps and solid connectivity}
\label{sec:supp_gap}
In the greedy trajectory, the base terminates at $z=-0.0465$, whereas the cylinder starts at $z=-0.0464$. The resulting gap of 0.0001 prevents contact, leaving two solids despite the union operation. The selected trajectory coordinates the base start position, extrusion depth, and cylinder origin such that both interfaces lie at $z=-0.0625$, recovering a single solid. This example illustrates why numerical precision and cross-parameter spatial dependencies both matter: even a small discrepancy at an interface can change the connectivity of the final geometry.
\par\medskip\noindent\begin{minipage}{\columnwidth}\centering
\includegraphics[width=\linewidth,keepaspectratio]{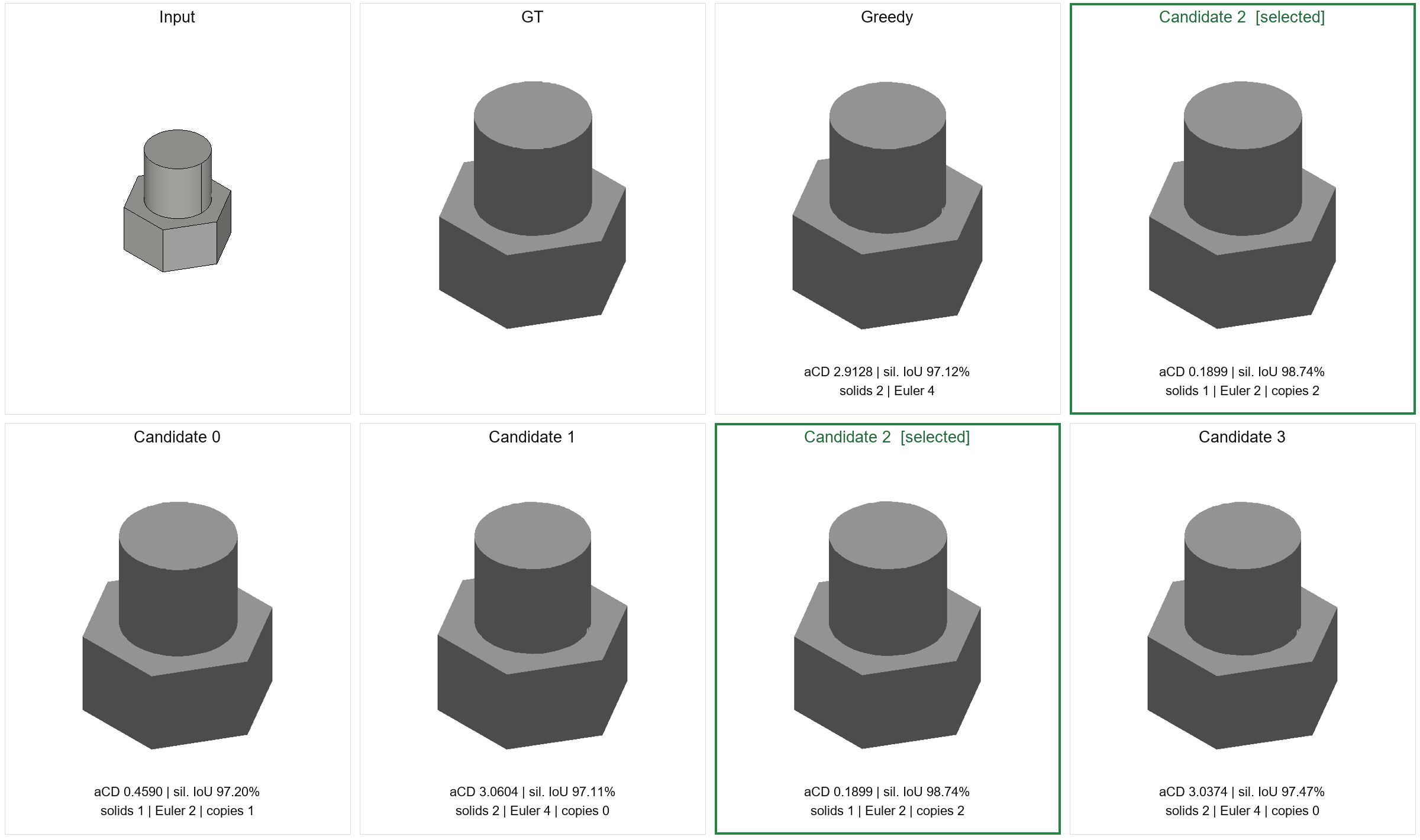}
\captionof{figure}{Interface alignment restores a single connected solid. (\texttt{deepcad\_44671\_0}) The gap is difficult to distinguish from the rendered view.}\label{fig:supp_gap}
\end{minipage}\par\medskip
\noindent\begin{minipage}{\columnwidth}
\centering
\small
\captionof{table}{Candidate scores and distillation weights. $\star$: selected candidate.}
\label{tab:supp_case4_scores}
\setlength{\tabcolsep}{0pt}
\renewcommand{\arraystretch}{1.1}
\begin{tabular}{@{}lllll@{}}
\toprule
\parbox[c]{0.280\linewidth}{\raggedright\strut Candidate\strut} & \parbox[c]{0.180\linewidth}{\centering\strut aCD\strut} & \parbox[c]{0.180\linewidth}{\centering\strut \shortstack{Sil. IoU\\(\%)}\strut} & \parbox[c]{0.180\linewidth}{\centering\strut $s_k$\strut} & \parbox[c]{0.180\linewidth}{\centering\strut $w_k$\strut} \\
\midrule
\parbox[c]{0.280\linewidth}{\raggedright\strut Greedy\strut} & \parbox[c]{0.180\linewidth}{\centering\strut 2.9128\strut} & \parbox[c]{0.180\linewidth}{\centering\strut 97.12\strut} & \parbox[c]{0.180\linewidth}{\centering\strut 1.0144\strut} & \parbox[c]{0.180\linewidth}{\centering\strut --\strut} \\
\parbox[c]{0.280\linewidth}{\raggedright\strut Candidate 0\strut} & \parbox[c]{0.180\linewidth}{\centering\strut 0.4590\strut} & \parbox[c]{0.180\linewidth}{\centering\strut 97.20\strut} & \parbox[c]{0.180\linewidth}{\centering\strut 1.0209\strut} & \parbox[c]{0.180\linewidth}{\centering\strut 0.3699\strut} \\
\parbox[c]{0.280\linewidth}{\raggedright\strut Candidate 1\strut} & \parbox[c]{0.180\linewidth}{\centering\strut 3.0604\strut} & \parbox[c]{0.180\linewidth}{\centering\strut 97.11\strut} & \parbox[c]{0.180\linewidth}{\centering\strut 1.0140\strut} & \parbox[c]{0.180\linewidth}{\centering\strut 0.0000\strut} \\
\parbox[c]{0.280\linewidth}{\raggedright\strut \textbf{Candidate 2 $\star$}\strut} & \parbox[c]{0.180\linewidth}{\centering\strut \textbf{0.1899}\strut} & \parbox[c]{0.180\linewidth}{\centering\strut \textbf{98.74}\strut} & \parbox[c]{0.180\linewidth}{\centering\strut \textbf{1.0369}\strut} & \parbox[c]{0.180\linewidth}{\centering\strut \textbf{0.6301}\strut} \\
\parbox[c]{0.280\linewidth}{\raggedright\strut Candidate 3\strut} & \parbox[c]{0.180\linewidth}{\centering\strut 3.0374\strut} & \parbox[c]{0.180\linewidth}{\centering\strut 97.47\strut} & \parbox[c]{0.180\linewidth}{\centering\strut 1.0176\strut} & \parbox[c]{0.180\linewidth}{\centering\strut 0.0000\strut} \\
\bottomrule
\end{tabular}
\end{minipage}
\par\medskip\noindent\begin{minipage}{\columnwidth}
\centering
\footnotesize
\captionof{table}{Key numerical parameters and executed geometry. A: Base start $z$ + extrusion; B: Base top $z$; C: Cylinder bottom $z$; D: Gap / solid count.}
\label{tab:supp_case4_params}
\setlength{\tabcolsep}{3pt}
\renewcommand{\arraystretch}{1.1}
\begin{tabular}{@{}lrrr@{}}
\toprule
\parbox[t]{0.08\linewidth}{\raggedright\strut ID\strut} & \parbox[t]{0.28\linewidth}{\centering\strut GT\strut} & \parbox[t]{0.28\linewidth}{\centering\strut Greedy\strut} & \parbox[t]{0.28\linewidth}{\centering\strut Selected\strut} \\
\midrule
\parbox[t]{0.08\linewidth}{\raggedright\strut A\strut} & \parbox[t]{0.28\linewidth}{\centering\strut -0.7500\newline + 0.6875\strut} & \parbox[t]{0.28\linewidth}{\centering\strut -0.7423\newline + 0.6958\strut} & \parbox[t]{0.28\linewidth}{\centering\strut -0.7500\newline + 0.6875\strut} \\
\parbox[t]{0.08\linewidth}{\raggedright\strut B\strut} & \parbox[t]{0.28\linewidth}{\centering\strut -0.0625\strut} & \parbox[t]{0.28\linewidth}{\centering\strut -0.0465\strut} & \parbox[t]{0.28\linewidth}{\centering\strut -0.0625\strut} \\
\parbox[t]{0.08\linewidth}{\raggedright\strut C\strut} & \parbox[t]{0.28\linewidth}{\centering\strut -0.0625\strut} & \parbox[t]{0.28\linewidth}{\centering\strut -0.0464\strut} & \parbox[t]{0.28\linewidth}{\centering\strut -0.0625\strut} \\
\parbox[t]{0.08\linewidth}{\raggedright\strut D\strut} & \parbox[t]{0.28\linewidth}{\centering\strut 0 / 1\strut} & \parbox[t]{0.28\linewidth}{\centering\strut 0.0001 / 2\strut} & \parbox[t]{0.28\linewidth}{\centering\strut 0 / 1\strut} \\
\bottomrule
\end{tabular}
\end{minipage}
\par\medskip

\subsubsection{Profile dimensions, placement, and component separation}
\label{sec:supp_sep}
The five construction steps retain the same rectangular sketch primitive types and composition operations. In the greedy output, two horizontal bars overlap by approximately 0.0004, and the third step produces a horizontally elongated rectangle rather than the intended vertically elongated one. The selected trajectory corrects the width, height, origin, and relative spacing, recovering five distinct solids and the GT Euler characteristic. In this case, preserving the intended geometry requires separation rather than connectivity. Geometric feedback favors the spatial relationships appropriate to the target, not a fixed preference for merging components.
\par\medskip\noindent\begin{minipage}{\columnwidth}\centering
\includegraphics[width=\linewidth,keepaspectratio]{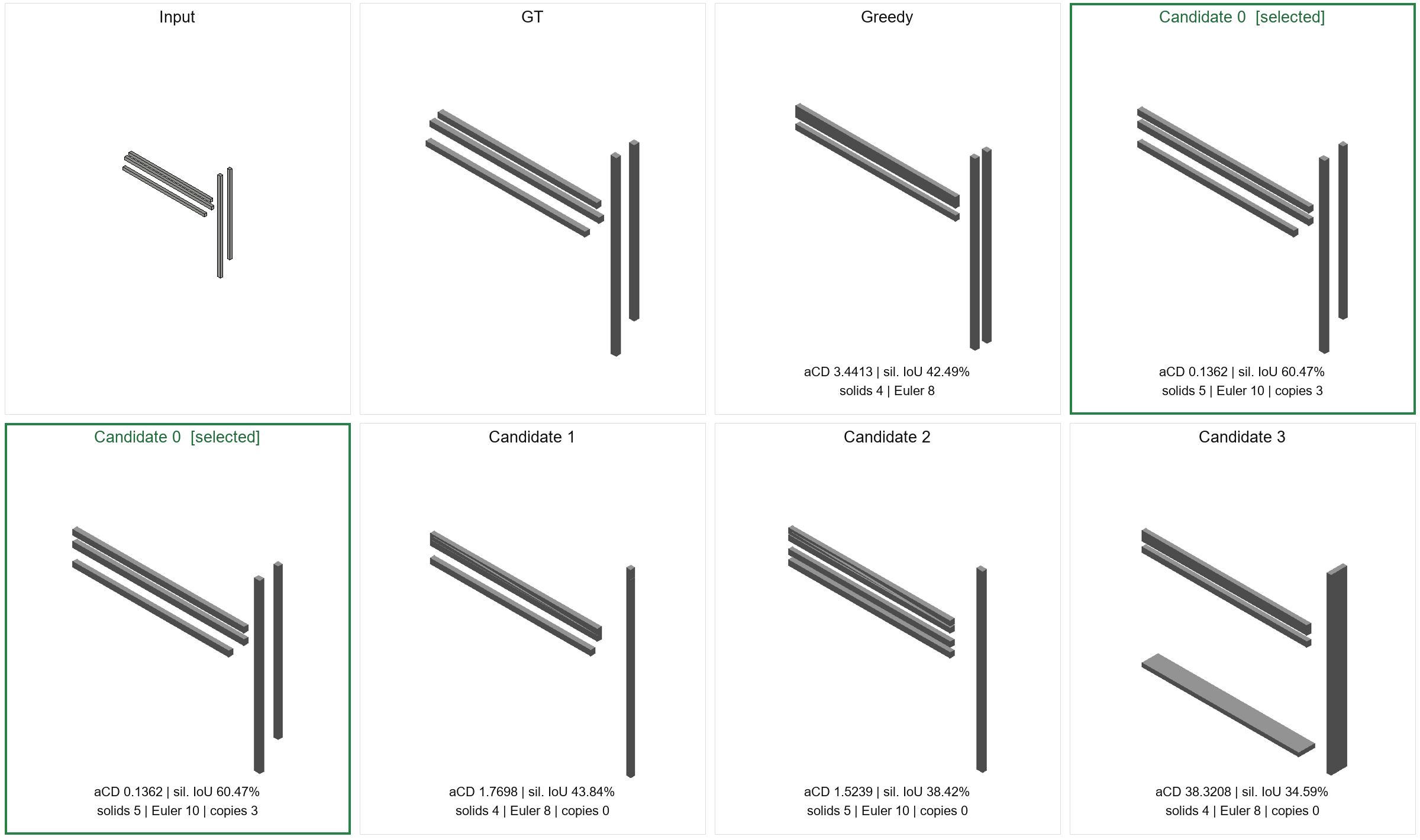}
\captionof{figure}{Coordinated profile dimensions and placement recover the intended separation of components. (\texttt{deepcad\_152372\_0})}\label{fig:supp_sep}
\end{minipage}\par\medskip
\noindent\begin{minipage}{\columnwidth}
\centering
\small
\captionof{table}{Candidate scores and distillation weights. $\star$: selected candidate.}
\label{tab:supp_case5_scores}
\setlength{\tabcolsep}{0pt}
\renewcommand{\arraystretch}{1.1}
\begin{tabular}{@{}lllll@{}}
\toprule
\parbox[c]{0.280\linewidth}{\raggedright\strut Candidate\strut} & \parbox[c]{0.180\linewidth}{\centering\strut aCD\strut} & \parbox[c]{0.180\linewidth}{\centering\strut \shortstack{Sil. IoU\\(\%)}\strut} & \parbox[c]{0.180\linewidth}{\centering\strut $s_k$\strut} & \parbox[c]{0.180\linewidth}{\centering\strut $w_k$\strut} \\
\midrule
\parbox[c]{0.280\linewidth}{\raggedright\strut Greedy\strut} & \parbox[c]{0.180\linewidth}{\centering\strut 3.4413\strut} & \parbox[c]{0.180\linewidth}{\centering\strut 42.49\strut} & \parbox[c]{0.180\linewidth}{\centering\strut 0.5169\strut} & \parbox[c]{0.180\linewidth}{\centering\strut --\strut} \\
\parbox[c]{0.280\linewidth}{\raggedright\strut \textbf{Candidate 0 $\star$}\strut} & \parbox[c]{0.180\linewidth}{\centering\strut \textbf{0.1362}\strut} & \parbox[c]{0.180\linewidth}{\centering\strut \textbf{60.47}\strut} & \parbox[c]{0.180\linewidth}{\centering\strut \textbf{0.7043}\strut} & \parbox[c]{0.180\linewidth}{\centering\strut \textbf{0.9988}\strut} \\
\parbox[c]{0.280\linewidth}{\raggedright\strut Candidate 1\strut} & \parbox[c]{0.180\linewidth}{\centering\strut 1.7698\strut} & \parbox[c]{0.180\linewidth}{\centering\strut 43.84\strut} & \parbox[c]{0.180\linewidth}{\centering\strut 0.4842\strut} & \parbox[c]{0.180\linewidth}{\centering\strut 0.0006\strut} \\
\parbox[c]{0.280\linewidth}{\raggedright\strut Candidate 2\strut} & \parbox[c]{0.180\linewidth}{\centering\strut 1.5239\strut} & \parbox[c]{0.180\linewidth}{\centering\strut 38.42\strut} & \parbox[c]{0.180\linewidth}{\centering\strut 0.4805\strut} & \parbox[c]{0.180\linewidth}{\centering\strut 0.0006\strut} \\
\parbox[c]{0.280\linewidth}{\raggedright\strut Candidate 3\strut} & \parbox[c]{0.180\linewidth}{\centering\strut 38.3208\strut} & \parbox[c]{0.180\linewidth}{\centering\strut 34.59\strut} & \parbox[c]{0.180\linewidth}{\centering\strut 0.3470\strut} & \parbox[c]{0.180\linewidth}{\centering\strut 0.0000\strut} \\
\bottomrule
\end{tabular}
\end{minipage}
\par\medskip\noindent\begin{minipage}{\columnwidth}
\centering
\footnotesize
\captionof{table}{Key numerical parameters and executed geometry. A: Step-3 rectangle width $\times$ height; B: Step-3 origin $x/z$; C: Step-3 extrusion depth; D: Solids / Euler characteristic.}
\label{tab:supp_case5_params}
\setlength{\tabcolsep}{3pt}
\renewcommand{\arraystretch}{1.1}
\begin{tabular}{@{}lrrr@{}}
\toprule
\parbox[t]{0.08\linewidth}{\raggedright\strut ID\strut} & \parbox[t]{0.28\linewidth}{\centering\strut GT\strut} & \parbox[t]{0.28\linewidth}{\centering\strut Greedy\strut} & \parbox[t]{0.28\linewidth}{\centering\strut Selected\strut} \\
\midrule
\parbox[t]{0.08\linewidth}{\raggedright\strut A\strut} & \parbox[t]{0.28\linewidth}{\centering\strut 0.0391\newline $\times$ 1.2379\strut} & \parbox[t]{0.28\linewidth}{\centering\strut 1.2500\newline $\times$ 0.0395\strut} & \parbox[t]{0.28\linewidth}{\centering\strut 0.0394\newline $\times$ 1.2188\strut} \\
\parbox[t]{0.08\linewidth}{\raggedright\strut B\strut} & \parbox[t]{0.28\linewidth}{\centering\strut 0.5807 /\newline -0.6906\strut} & \parbox[t]{0.28\linewidth}{\centering\strut -0.7500 /\newline 0.1797\strut} & \parbox[t]{0.28\linewidth}{\centering\strut 0.5782 /\newline -0.6875\strut} \\
\parbox[t]{0.08\linewidth}{\raggedright\strut C\strut} & \parbox[t]{0.28\linewidth}{\centering\strut 0.0337\strut} & \parbox[t]{0.28\linewidth}{\centering\strut 0.0313\strut} & \parbox[t]{0.28\linewidth}{\centering\strut 0.0312\strut} \\
\parbox[t]{0.08\linewidth}{\raggedright\strut D\strut} & \parbox[t]{0.28\linewidth}{\centering\strut 5 / 10\strut} & \parbox[t]{0.28\linewidth}{\centering\strut 4 / 8\strut} & \parbox[t]{0.28\linewidth}{\centering\strut 5 / 10\strut} \\
\bottomrule
\end{tabular}
\end{minipage}
\par\medskip

\section{Generalization Across MLLM Backbones}
\label{sec:supp_backbones}
To assess whether the numerical modeling framework is tied to a specific multimodal large language model (MLLM), we compare Plain SFT and NumCAD on DeepCAD using Qwen3-VL-2B, InternVL3-8B, and Qwen3-VL-8B. Table~\ref{tab:supp_backbones} shows improvements in mean CD, median CD, IoU, and IR for all three backbones. The gains across different model sizes and architectures support the applicability of the numerical modeling framework beyond the backbone used in the main experiments. Qwen3-VL-8B, the backbone of the main paper, reduces mean CD from 3.1363 to 1.7741 (43.43\%).
\par\medskip
\noindent\begin{minipage}{\columnwidth}
\centering
\small
\captionof{table}{DeepCAD reconstruction across MLLM backbones.}
\label{tab:supp_backbones}
\setlength{\tabcolsep}{0pt}
\renewcommand{\arraystretch}{1.1}
\begin{tabular}{@{}llllll@{}}
\toprule
\parbox[c]{0.260\linewidth}{\raggedright\strut Backbone\strut} & \parbox[c]{0.190\linewidth}{\raggedright\strut Method\strut} & \parbox[c]{0.150\linewidth}{\centering\strut \shortstack{CD\\Mean $\downarrow$}\strut} & \parbox[c]{0.160\linewidth}{\centering\strut \shortstack{CD\\Median $\downarrow$}\strut} & \parbox[c]{0.120\linewidth}{\centering\strut \shortstack{IoU\\(\%) $\uparrow$}\strut} & \parbox[c]{0.120\linewidth}{\centering\strut \shortstack{IR\\(\%) $\downarrow$}\strut} \\
\midrule
\parbox[c]{0.260\linewidth}{\raggedright\strut Qwen3-VL-2B\strut} & \parbox[c]{0.190\linewidth}{\raggedright\strut Plain SFT\strut} & \parbox[c]{0.150\linewidth}{\centering\strut 4.0730\strut} & \parbox[c]{0.160\linewidth}{\centering\strut 0.2495\strut} & \parbox[c]{0.120\linewidth}{\centering\strut 79.23\strut} & \parbox[c]{0.120\linewidth}{\centering\strut 2.03\strut} \\
\parbox[c]{0.260\linewidth}{\raggedright\strut Qwen3-VL-2B\strut} & \parbox[c]{0.190\linewidth}{\raggedright\strut NumCAD\strut} & \parbox[c]{0.150\linewidth}{\centering\strut 2.4624\strut} & \parbox[c]{0.160\linewidth}{\centering\strut 0.2296\strut} & \parbox[c]{0.120\linewidth}{\centering\strut 81.60\strut} & \parbox[c]{0.120\linewidth}{\centering\strut 1.13\strut} \\
\parbox[c]{0.260\linewidth}{\raggedright\strut InternVL3-8B\strut} & \parbox[c]{0.190\linewidth}{\raggedright\strut Plain SFT\strut} & \parbox[c]{0.150\linewidth}{\centering\strut 3.7717\strut} & \parbox[c]{0.160\linewidth}{\centering\strut 0.2610\strut} & \parbox[c]{0.120\linewidth}{\centering\strut 78.54\strut} & \parbox[c]{0.120\linewidth}{\centering\strut 1.10\strut} \\
\parbox[c]{0.260\linewidth}{\raggedright\strut InternVL3-8B\strut} & \parbox[c]{0.190\linewidth}{\raggedright\strut NumCAD\strut} & \parbox[c]{0.150\linewidth}{\centering\strut 2.2502\strut} & \parbox[c]{0.160\linewidth}{\centering\strut 0.2310\strut} & \parbox[c]{0.120\linewidth}{\centering\strut 81.55\strut} & \parbox[c]{0.120\linewidth}{\centering\strut 0.72\strut} \\
\parbox[c]{0.260\linewidth}{\raggedright\strut Qwen3-VL-8B\strut} & \parbox[c]{0.190\linewidth}{\raggedright\strut Plain SFT\strut} & \parbox[c]{0.150\linewidth}{\centering\strut 3.1363\strut} & \parbox[c]{0.160\linewidth}{\centering\strut 0.2336\strut} & \parbox[c]{0.120\linewidth}{\centering\strut 79.55\strut} & \parbox[c]{0.120\linewidth}{\centering\strut 1.72\strut} \\
\parbox[c]{0.260\linewidth}{\raggedright\strut Qwen3-VL-8B\strut} & \parbox[c]{0.190\linewidth}{\raggedright\strut NumCAD\strut} & \parbox[c]{0.150\linewidth}{\centering\strut 1.7741\strut} & \parbox[c]{0.160\linewidth}{\centering\strut 0.22\strut} & \parbox[c]{0.120\linewidth}{\centering\strut 82.54\strut} & \parbox[c]{0.120\linewidth}{\centering\strut 0.78\strut} \\
\bottomrule
\end{tabular}
\end{minipage}\par\medskip

\section{Additional Self-Distillation Under Combined-Data Training}
\label{sec:supp_jointsd}
We further evaluate geometry-feedback-guided self-distillation in the extended multimodal setting. Starting from a model trained on the combined datasets for two epochs, we continue with one epoch of self-distillation and evaluate both checkpoints on DeepCAD with four RGB views and a point cloud.
\par\medskip
\noindent\begin{minipage}{\columnwidth}
\centering
\small
\captionof{table}{Additional self-distillation under combined-data training on DeepCAD (4 RGB views + point cloud).}
\label{tab:supp_jointsd}
\setlength{\tabcolsep}{0pt}
\renewcommand{\arraystretch}{1.1}
\begin{tabular}{@{}lllll@{}}
\toprule
\parbox[c]{0.340\linewidth}{\raggedright\strut Stage\strut} & \parbox[c]{0.170\linewidth}{\centering\strut \shortstack{CD\\Mean $\downarrow$}\strut} & \parbox[c]{0.170\linewidth}{\centering\strut \shortstack{CD\\Median $\downarrow$}\strut} & \parbox[c]{0.160\linewidth}{\centering\strut \shortstack{IoU\\(\%) $\uparrow$}\strut} & \parbox[c]{0.160\linewidth}{\centering\strut \shortstack{IR\\(\%) $\downarrow$}\strut} \\
\midrule
\parbox[c]{0.340\linewidth}{\raggedright\strut Before distillation\newline (2 epochs)\strut} & \parbox[c]{0.170\linewidth}{\centering\strut 1.1466\strut} & \parbox[c]{0.170\linewidth}{\centering\strut 0.1825\strut} & \parbox[c]{0.160\linewidth}{\centering\strut 87.82\strut} & \parbox[c]{0.160\linewidth}{\centering\strut 0.65\strut} \\
\parbox[c]{0.340\linewidth}{\raggedright\strut + Self-distillation\newline (1 epoch)\strut} & \parbox[c]{0.170\linewidth}{\centering\strut 0.8611\strut} & \parbox[c]{0.170\linewidth}{\centering\strut 0.1746\strut} & \parbox[c]{0.160\linewidth}{\centering\strut 88.8\strut} & \parbox[c]{0.160\linewidth}{\centering\strut 0.45\strut} \\
\bottomrule
\end{tabular}
\end{minipage}\par\medskip
Self-distillation reduces mean CD by 24.90\% and median CD by 4.33\%, increases IoU by 0.98 percentage points, and decreases IR by 0.20 percentage points. The improvement extends the geometric benefits observed in the main paper's DeepCAD-only component ablation to a combined-data, multimodal configuration.

\section{Extension to Multi-View and Point-Cloud Inputs}
\label{sec:supp_modalities}
The main paper focuses on single-image parametric CAD reconstruction. To further examine the applicability of numerical modeling when richer geometric observations are available, we evaluate the combined-data NumCAD model with four RGB views, a point cloud, and their combination on DeepCAD and Fusion360. The following results use the metrics of the main paper: mean/median CD ($\times10^3$), volumetric IoU, and IR. Published baseline values follow their original evaluation protocols. D/N denotes estimated depth and normals, and -- denotes an unreported value.
\par\medskip
\noindent\begin{minipage}{\columnwidth}
\centering
\footnotesize
\captionof{table}{Extended input-modality comparison on DeepCAD. Input: V = 4 RGB, P = point cloud, VP = 4 RGB + point cloud, MP = multi-view to point cloud, T = text, I = 1 RGB, ID = 1 RGB + estimated D/N.}
\label{tab:supp_modaldeep}
\setlength{\tabcolsep}{0pt}
\renewcommand{\arraystretch}{1.1}
\begin{tabular}{@{}llllll@{}}
\toprule
\parbox[c]{0.400\linewidth}{\raggedright\strut Method\strut} & \parbox[c]{0.080\linewidth}{\centering\strut Input\strut} & \parbox[c]{0.140\linewidth}{\centering\strut \shortstack{CD\\Mean $\downarrow$}\strut} & \parbox[c]{0.140\linewidth}{\centering\strut \shortstack{CD\\Median $\downarrow$}\strut} & \parbox[c]{0.120\linewidth}{\centering\strut \shortstack{IoU\\(\%) $\uparrow$}\strut} & \parbox[c]{0.120\linewidth}{\centering\strut \shortstack{IR\\(\%) $\downarrow$}\strut} \\
\midrule
\parbox[c]{0.400\linewidth}{\raggedright\strut NumCAD\strut} & \parbox[c]{0.080\linewidth}{\centering\strut V\strut} & \parbox[c]{0.140\linewidth}{\centering\strut 0.7435\strut} & \parbox[c]{0.140\linewidth}{\centering\strut 0.1900\strut} & \parbox[c]{0.120\linewidth}{\centering\strut 85.7\strut} & \parbox[c]{0.120\linewidth}{\centering\strut 0.35\strut} \\
\parbox[c]{0.400\linewidth}{\raggedright\strut NumCAD\strut} & \parbox[c]{0.080\linewidth}{\centering\strut P\strut} & \parbox[c]{0.140\linewidth}{\centering\strut 0.9000\strut} & \parbox[c]{0.140\linewidth}{\centering\strut 0.1824\strut} & \parbox[c]{0.120\linewidth}{\centering\strut 87.7\strut} & \parbox[c]{0.120\linewidth}{\centering\strut 0.49\strut} \\
\parbox[c]{0.400\linewidth}{\raggedright\strut NumCAD\strut} & \parbox[c]{0.080\linewidth}{\centering\strut VP\strut} & \parbox[c]{0.140\linewidth}{\centering\strut 0.8611\strut} & \parbox[c]{0.140\linewidth}{\centering\strut 0.1746\strut} & \parbox[c]{0.120\linewidth}{\centering\strut 88.8\strut} & \parbox[c]{0.120\linewidth}{\centering\strut 0.45\strut} \\
\parbox[c]{0.400\linewidth}{\raggedright\strut Cadrille\strut} & \parbox[c]{0.080\linewidth}{\centering\strut P\strut} & \parbox[c]{0.140\linewidth}{\centering\strut 3.43\strut} & \parbox[c]{0.140\linewidth}{\centering\strut 0.25\strut} & \parbox[c]{0.120\linewidth}{\centering\strut 79.4\strut} & \parbox[c]{0.120\linewidth}{\centering\strut 0.4\strut} \\
\parbox[c]{0.400\linewidth}{\raggedright\strut Cadrille\strut} & \parbox[c]{0.080\linewidth}{\centering\strut VP\strut} & \parbox[c]{0.140\linewidth}{\centering\strut 3.57\strut} & \parbox[c]{0.140\linewidth}{\centering\strut 0.25\strut} & \parbox[c]{0.120\linewidth}{\centering\strut 78.2\strut} & \parbox[c]{0.120\linewidth}{\centering\strut 0.5\strut} \\
\parbox[c]{0.400\linewidth}{\raggedright\strut Cadrille\strut} & \parbox[c]{0.080\linewidth}{\centering\strut T\strut} & \parbox[c]{0.140\linewidth}{\centering\strut 4.24\strut} & \parbox[c]{0.140\linewidth}{\centering\strut 0.21\strut} & \parbox[c]{0.120\linewidth}{\centering\strut 81.1\strut} & \parbox[c]{0.120\linewidth}{\centering\strut 1.4\strut} \\
\parbox[c]{0.400\linewidth}{\raggedright\strut CAD-Recode\strut} & \parbox[c]{0.080\linewidth}{\centering\strut P\strut} & \parbox[c]{0.140\linewidth}{\centering\strut 0.83\strut} & \parbox[c]{0.140\linewidth}{\centering\strut 0.18\strut} & \parbox[c]{0.120\linewidth}{\centering\strut 87.1\strut} & \parbox[c]{0.120\linewidth}{\centering\strut 3.1\strut} \\
\parbox[c]{0.400\linewidth}{\raggedright\strut CAD-SIGNet\strut} & \parbox[c]{0.080\linewidth}{\centering\strut P\strut} & \parbox[c]{0.140\linewidth}{\centering\strut 6.81\strut} & \parbox[c]{0.140\linewidth}{\centering\strut 0.29\strut} & \parbox[c]{0.120\linewidth}{\centering\strut 77.3\strut} & \parbox[c]{0.120\linewidth}{\centering\strut 5.0\strut} \\
\parbox[c]{0.400\linewidth}{\raggedright\strut PointNet $\to$ DeepCAD\strut} & \parbox[c]{0.080\linewidth}{\centering\strut P\strut} & \parbox[c]{0.140\linewidth}{\centering\strut 42.5\strut} & \parbox[c]{0.140\linewidth}{\centering\strut 9.64\strut} & \parbox[c]{0.120\linewidth}{\centering\strut 46.7\strut} & \parbox[c]{0.120\linewidth}{\centering\strut 7.1\strut} \\
\parbox[c]{0.400\linewidth}{\raggedright\strut Point-BERT $\to$ HNC-CAD\strut} & \parbox[c]{0.080\linewidth}{\centering\strut P\strut} & \parbox[c]{0.140\linewidth}{\centering\strut --\strut} & \parbox[c]{0.140\linewidth}{\centering\strut 8.64\strut} & \parbox[c]{0.120\linewidth}{\centering\strut 65.3\strut} & \parbox[c]{0.120\linewidth}{\centering\strut 5.6\strut} \\
\parbox[c]{0.400\linewidth}{\raggedright\strut MultiCAD\strut} & \parbox[c]{0.080\linewidth}{\centering\strut P\strut} & \parbox[c]{0.140\linewidth}{\centering\strut --\strut} & \parbox[c]{0.140\linewidth}{\centering\strut 8.09\strut} & \parbox[c]{0.120\linewidth}{\centering\strut --\strut} & \parbox[c]{0.120\linewidth}{\centering\strut 11.5\strut} \\
\parbox[c]{0.400\linewidth}{\raggedright\strut TransCAD\strut} & \parbox[c]{0.080\linewidth}{\centering\strut P\strut} & \parbox[c]{0.140\linewidth}{\centering\strut --\strut} & \parbox[c]{0.140\linewidth}{\centering\strut 4.51\strut} & \parbox[c]{0.120\linewidth}{\centering\strut 65.5\strut} & \parbox[c]{0.120\linewidth}{\centering\strut 1.1\strut} \\
\parbox[c]{0.400\linewidth}{\raggedright\strut PrismCAD\strut} & \parbox[c]{0.080\linewidth}{\centering\strut P\strut} & \parbox[c]{0.140\linewidth}{\centering\strut --\strut} & \parbox[c]{0.140\linewidth}{\centering\strut 4.28\strut} & \parbox[c]{0.120\linewidth}{\centering\strut 72.1\strut} & \parbox[c]{0.120\linewidth}{\centering\strut 16.2\strut} \\
\parbox[c]{0.400\linewidth}{\raggedright\strut Point2Cyl\strut} & \parbox[c]{0.080\linewidth}{\centering\strut P\strut} & \parbox[c]{0.140\linewidth}{\centering\strut --\strut} & \parbox[c]{0.140\linewidth}{\centering\strut 4.27\strut} & \parbox[c]{0.120\linewidth}{\centering\strut 73.8\strut} & \parbox[c]{0.120\linewidth}{\centering\strut 3.9\strut} \\
\parbox[c]{0.400\linewidth}{\raggedright\strut CAD-Diffuser\strut} & \parbox[c]{0.080\linewidth}{\centering\strut P\strut} & \parbox[c]{0.140\linewidth}{\centering\strut --\strut} & \parbox[c]{0.140\linewidth}{\centering\strut 3.02\strut} & \parbox[c]{0.120\linewidth}{\centering\strut 74.3\strut} & \parbox[c]{0.120\linewidth}{\centering\strut 1.5\strut} \\
\parbox[c]{0.400\linewidth}{\raggedright\strut LRM $\to$ CAD-Recode\strut} & \parbox[c]{0.080\linewidth}{\centering\strut MP\strut} & \parbox[c]{0.140\linewidth}{\centering\strut 3.36\strut} & \parbox[c]{0.140\linewidth}{\centering\strut 0.53\strut} & \parbox[c]{0.120\linewidth}{\centering\strut 69.8\strut} & \parbox[c]{0.120\linewidth}{\centering\strut 14.3\strut} \\
\parbox[c]{0.400\linewidth}{\raggedright\strut DINOv2 $\to$ HNC-CAD\strut} & \parbox[c]{0.080\linewidth}{\centering\strut I\strut} & \parbox[c]{0.140\linewidth}{\centering\strut --\strut} & \parbox[c]{0.140\linewidth}{\centering\strut 2.14\strut} & \parbox[c]{0.120\linewidth}{\centering\strut --\strut} & \parbox[c]{0.120\linewidth}{\centering\strut 11.40\strut} \\
\parbox[c]{0.400\linewidth}{\raggedright\strut DINOv2 $\to$ DeepCAD\strut} & \parbox[c]{0.080\linewidth}{\centering\strut I\strut} & \parbox[c]{0.140\linewidth}{\centering\strut --\strut} & \parbox[c]{0.140\linewidth}{\centering\strut 1.26\strut} & \parbox[c]{0.120\linewidth}{\centering\strut --\strut} & \parbox[c]{0.120\linewidth}{\centering\strut 12.30\strut} \\
\parbox[c]{0.400\linewidth}{\raggedright\strut CADCrafter\strut} & \parbox[c]{0.080\linewidth}{\centering\strut ID\strut} & \parbox[c]{0.140\linewidth}{\centering\strut --\strut} & \parbox[c]{0.140\linewidth}{\centering\strut 0.49\strut} & \parbox[c]{0.120\linewidth}{\centering\strut --\strut} & \parbox[c]{0.120\linewidth}{\centering\strut 4.20\strut} \\
\parbox[c]{0.400\linewidth}{\raggedright\strut GPT-4o-mini\strut} & \parbox[c]{0.080\linewidth}{\centering\strut V\strut} & \parbox[c]{0.140\linewidth}{\centering\strut --\strut} & \parbox[c]{0.140\linewidth}{\centering\strut 2.37\strut} & \parbox[c]{0.120\linewidth}{\centering\strut 60.4\strut} & \parbox[c]{0.120\linewidth}{\centering\strut 15.9\strut} \\
\parbox[c]{0.400\linewidth}{\raggedright\strut BERT $\to$ DeepCAD\strut} & \parbox[c]{0.080\linewidth}{\centering\strut T\strut} & \parbox[c]{0.140\linewidth}{\centering\strut 97.9\strut} & \parbox[c]{0.140\linewidth}{\centering\strut 32.82\strut} & \parbox[c]{0.120\linewidth}{\centering\strut --\strut} & \parbox[c]{0.120\linewidth}{\centering\strut 10.0\strut} \\
\parbox[c]{0.400\linewidth}{\raggedright\strut CADmium\strut} & \parbox[c]{0.080\linewidth}{\centering\strut T\strut} & \parbox[c]{0.140\linewidth}{\centering\strut --\strut} & \parbox[c]{0.140\linewidth}{\centering\strut 0.38\strut} & \parbox[c]{0.120\linewidth}{\centering\strut --\strut} & \parbox[c]{0.120\linewidth}{\centering\strut 4.3\strut} \\
\parbox[c]{0.400\linewidth}{\raggedright\strut Text2CAD\strut} & \parbox[c]{0.080\linewidth}{\centering\strut T\strut} & \parbox[c]{0.140\linewidth}{\centering\strut 26.4\strut} & \parbox[c]{0.140\linewidth}{\centering\strut 0.37\strut} & \parbox[c]{0.120\linewidth}{\centering\strut 71.5\strut} & \parbox[c]{0.120\linewidth}{\centering\strut 3.7\strut} \\
\parbox[c]{0.400\linewidth}{\raggedright\strut CAD-Coder\strut} & \parbox[c]{0.080\linewidth}{\centering\strut T\strut} & \parbox[c]{0.140\linewidth}{\centering\strut 74.6\strut} & \parbox[c]{0.140\linewidth}{\centering\strut 0.33\strut} & \parbox[c]{0.120\linewidth}{\centering\strut --\strut} & \parbox[c]{0.120\linewidth}{\centering\strut 5.3\strut} \\
\parbox[c]{0.400\linewidth}{\raggedright\strut Text-to-CadQuery\strut} & \parbox[c]{0.080\linewidth}{\centering\strut T\strut} & \parbox[c]{0.140\linewidth}{\centering\strut 11.8\strut} & \parbox[c]{0.140\linewidth}{\centering\strut 0.22\strut} & \parbox[c]{0.120\linewidth}{\centering\strut --\strut} & \parbox[c]{0.120\linewidth}{\centering\strut 1.3\strut} \\
\bottomrule
\end{tabular}
\end{minipage}\par\medskip

\begin{figure*}[!t]
\centering
\includegraphics[width=\textwidth]{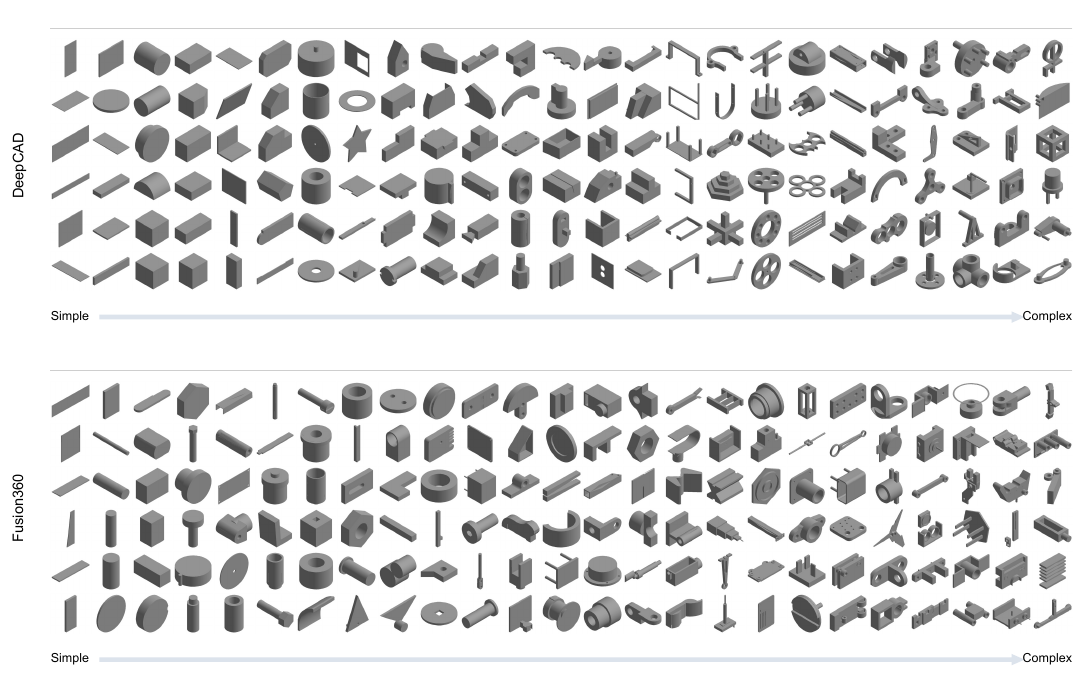}
\caption{Additional NumCAD reconstructions on DeepCAD (top) and Fusion360 (bottom), arranged from simple to complex geometry (left to right).}
\label{fig:supp_gallery}
\end{figure*}

\par\medskip
\noindent\begin{minipage}{\columnwidth}
\centering
\footnotesize
\captionof{table}{Extended input-modality comparison on Fusion360. Input: V = 4 RGB, P = point cloud, VP = 4 RGB + point cloud, MP = multi-view to point cloud.}
\label{tab:supp_modalfusion}
\setlength{\tabcolsep}{0pt}
\renewcommand{\arraystretch}{1.1}
\begin{tabular}{@{}llllll@{}}
\toprule
\parbox[c]{0.400\linewidth}{\raggedright\strut Method\strut} & \parbox[c]{0.080\linewidth}{\centering\strut Input\strut} & \parbox[c]{0.140\linewidth}{\centering\strut \shortstack{CD\\Mean $\downarrow$}\strut} & \parbox[c]{0.140\linewidth}{\centering\strut \shortstack{CD\\Median $\downarrow$}\strut} & \parbox[c]{0.120\linewidth}{\centering\strut \shortstack{IoU\\(\%) $\uparrow$}\strut} & \parbox[c]{0.120\linewidth}{\centering\strut \shortstack{IR\\(\%) $\downarrow$}\strut} \\
\midrule
\parbox[c]{0.400\linewidth}{\raggedright\strut NumCAD\strut} & \parbox[c]{0.080\linewidth}{\centering\strut V\strut} & \parbox[c]{0.140\linewidth}{\centering\strut 1.6190\strut} & \parbox[c]{0.140\linewidth}{\centering\strut 0.2120\strut} & \parbox[c]{0.120\linewidth}{\centering\strut 73.5\strut} & \parbox[c]{0.120\linewidth}{\centering\strut 3.0\strut} \\
\parbox[c]{0.400\linewidth}{\raggedright\strut NumCAD\strut} & \parbox[c]{0.080\linewidth}{\centering\strut P\strut} & \parbox[c]{0.140\linewidth}{\centering\strut 1.5470\strut} & \parbox[c]{0.140\linewidth}{\centering\strut 0.1980\strut} & \parbox[c]{0.120\linewidth}{\centering\strut 75.4\strut} & \parbox[c]{0.120\linewidth}{\centering\strut 2.0\strut} \\
\parbox[c]{0.400\linewidth}{\raggedright\strut NumCAD\strut} & \parbox[c]{0.080\linewidth}{\centering\strut VP\strut} & \parbox[c]{0.140\linewidth}{\centering\strut 1.7630\strut} & \parbox[c]{0.140\linewidth}{\centering\strut 0.1800\strut} & \parbox[c]{0.120\linewidth}{\centering\strut 77.9\strut} & \parbox[c]{0.120\linewidth}{\centering\strut 3.5\strut} \\
\parbox[c]{0.400\linewidth}{\raggedright\strut Cadrille\strut} & \parbox[c]{0.080\linewidth}{\centering\strut P\strut} & \parbox[c]{0.140\linewidth}{\centering\strut --\strut} & \parbox[c]{0.140\linewidth}{\centering\strut 0.66\strut} & \parbox[c]{0.120\linewidth}{\centering\strut 63.7\strut} & \parbox[c]{0.120\linewidth}{\centering\strut 0.6\strut} \\
\parbox[c]{0.400\linewidth}{\raggedright\strut Cadrille\strut} & \parbox[c]{0.080\linewidth}{\centering\strut V\strut} & \parbox[c]{0.140\linewidth}{\centering\strut --\strut} & \parbox[c]{0.140\linewidth}{\centering\strut 0.23\strut} & \parbox[c]{0.120\linewidth}{\centering\strut 75.2\strut} & \parbox[c]{0.120\linewidth}{\centering\strut 2.6\strut} \\
\parbox[c]{0.400\linewidth}{\raggedright\strut CAD-SIGNet\strut} & \parbox[c]{0.080\linewidth}{\centering\strut P\strut} & \parbox[c]{0.140\linewidth}{\centering\strut --\strut} & \parbox[c]{0.140\linewidth}{\centering\strut 0.70\strut} & \parbox[c]{0.120\linewidth}{\centering\strut 58.4\strut} & \parbox[c]{0.120\linewidth}{\centering\strut 9.3\strut} \\
\parbox[c]{0.400\linewidth}{\raggedright\strut PointNet $\to$ DeepCAD\strut} & \parbox[c]{0.080\linewidth}{\centering\strut P\strut} & \parbox[c]{0.140\linewidth}{\centering\strut 76.1\strut} & \parbox[c]{0.140\linewidth}{\centering\strut --\strut} & \parbox[c]{0.120\linewidth}{\centering\strut --\strut} & \parbox[c]{0.120\linewidth}{\centering\strut --\strut} \\
\parbox[c]{0.400\linewidth}{\raggedright\strut DeepCAD\strut} & \parbox[c]{0.080\linewidth}{\centering\strut P\strut} & \parbox[c]{0.140\linewidth}{\centering\strut --\strut} & \parbox[c]{0.140\linewidth}{\centering\strut 89.2\strut} & \parbox[c]{0.120\linewidth}{\centering\strut 39.9\strut} & \parbox[c]{0.120\linewidth}{\centering\strut 25.2\strut} \\
\parbox[c]{0.400\linewidth}{\raggedright\strut MultiCAD\strut} & \parbox[c]{0.080\linewidth}{\centering\strut P\strut} & \parbox[c]{0.140\linewidth}{\centering\strut --\strut} & \parbox[c]{0.140\linewidth}{\centering\strut 42.2\strut} & \parbox[c]{0.120\linewidth}{\centering\strut --\strut} & \parbox[c]{0.120\linewidth}{\centering\strut 16.5\strut} \\
\parbox[c]{0.400\linewidth}{\raggedright\strut HNC-CAD\strut} & \parbox[c]{0.080\linewidth}{\centering\strut P\strut} & \parbox[c]{0.140\linewidth}{\centering\strut --\strut} & \parbox[c]{0.140\linewidth}{\centering\strut 36.8\strut} & \parbox[c]{0.120\linewidth}{\centering\strut 63.5\strut} & \parbox[c]{0.120\linewidth}{\centering\strut 7.3\strut} \\
\parbox[c]{0.400\linewidth}{\raggedright\strut TransCAD\strut} & \parbox[c]{0.080\linewidth}{\centering\strut P\strut} & \parbox[c]{0.140\linewidth}{\centering\strut --\strut} & \parbox[c]{0.140\linewidth}{\centering\strut 33.4\strut} & \parbox[c]{0.120\linewidth}{\centering\strut 60.2\strut} & \parbox[c]{0.120\linewidth}{\centering\strut 2.4\strut} \\
\parbox[c]{0.400\linewidth}{\raggedright\strut CAD-Diffuser\strut} & \parbox[c]{0.080\linewidth}{\centering\strut P\strut} & \parbox[c]{0.140\linewidth}{\centering\strut --\strut} & \parbox[c]{0.140\linewidth}{\centering\strut 3.85\strut} & \parbox[c]{0.120\linewidth}{\centering\strut 63.2\strut} & \parbox[c]{0.120\linewidth}{\centering\strut 1.7\strut} \\
\parbox[c]{0.400\linewidth}{\raggedright\strut CAD-MLLM\strut} & \parbox[c]{0.080\linewidth}{\centering\strut P\strut} & \parbox[c]{0.140\linewidth}{\centering\strut 33.9\strut} & \parbox[c]{0.140\linewidth}{\centering\strut --\strut} & \parbox[c]{0.120\linewidth}{\centering\strut --\strut} & \parbox[c]{0.120\linewidth}{\centering\strut --\strut} \\
\parbox[c]{0.400\linewidth}{\raggedright\strut LRM $\to$ CAD-Recode\strut} & \parbox[c]{0.080\linewidth}{\centering\strut MP\strut} & \parbox[c]{0.140\linewidth}{\centering\strut 4.33\strut} & \parbox[c]{0.140\linewidth}{\centering\strut 0.62\strut} & \parbox[c]{0.120\linewidth}{\centering\strut 62.5\strut} & \parbox[c]{0.120\linewidth}{\centering\strut 18.7\strut} \\
\bottomrule
\end{tabular}
\end{minipage}\par\medskip
\subsection{Effect of input modality}
Combining four views and a point cloud achieves the lowest median CD and highest volumetric IoU among the tested NumCAD configurations on both datasets, suggesting that complementary observations improve typical reconstruction accuracy and volumetric overlap. Four-view input yields the lowest mean CD and IR on DeepCAD, whereas point-cloud input yields the lowest mean CD and IR on Fusion360. Different input configurations thus offer distinct trade-offs between typical accuracy, large geometric errors, and program validity.

\subsection{Comparison with existing methods}
Under point-cloud input on DeepCAD, NumCAD achieves lower mean and median CD and higher IoU than Cadrille, while achieving higher IoU and lower IR than CAD-Recode. On Fusion360, point-cloud NumCAD achieves a median CD of 0.1980 and IoU of 75.4\%, compared with 0.66 and 63.7\% for Cadrille. Its IR is nevertheless higher on Fusion360. These comparisons indicate that the numerical reasoning framework remains useful with richer input modalities, complementing the single-image results of the main paper.

\section{Additional Qualitative Results}
\label{sec:supp_gallery}
Figure~\ref{fig:supp_gallery} presents additional NumCAD reconstructions on DeepCAD and Fusion360, arranged from simple to increasingly complex geometry. The galleries span planar and cylindrical primitives, stepped profiles, hollow shapes, and more intricate combinations of extrusions, cuts, and spatially arranged features. More complex shapes illustrate the need to coordinate dimensions, workplane positions, and feature extents across construction steps. All displayed models are NumCAD outputs; the galleries provide a qualitative view of the range of reconstructed geometry.
\FloatBarrier

\end{document}